%% file: iclr2027_conference_2.tex
\documentclass{article}

\usepackage{iclr2027_conference,times}
\input{math_commands.tex}

\usepackage{hyperref}
\usepackage{url}
\usepackage{booktabs}
\usepackage{multirow}
\usepackage{array}
\usepackage{amsmath,amssymb,mathtools}
\usepackage{graphicx}
\usepackage{xcolor}
\usepackage{enumitem}
\usepackage{float}
\usepackage{algorithm}
\usepackage{algpseudocode}

\definecolor{RSorange}{HTML}{C65D16}
\definecolor{RSgreen}{HTML}{4F7F2A}
\definecolor{RSblue}{HTML}{2F67A8}

\title{RestoreSteer: Adaptive Flow Control for Faithful Image Restoration}

\author{
Jinwen Liang\textsuperscript{1},
Jie Liu\textsuperscript{1,2}\thanks{Corresponding authors.}\,,
Jie Tang\textsuperscript{1}\footnotemark[1] \\
\textsuperscript{1}State Key Laboratory for Novel Software Technology, Nanjing University, China\\
\textsuperscript{2}School of Intelligence Science and Technology, Nanjing University, China\\
\texttt{liangjinwen@smail.nju.edu.cn, \{liujie,tangjie\}@nju.edu.cn}
}

\iclrfinalcopy
\begin{document}
\maketitle


\begin{abstract}
Flow-based image editors provide strong generative priors for image
restoration, but perceptually plausible outputs can deviate from the scene
supported by a degraded observation, limiting restoration fidelity. We regard
a restoration as faithful when it preserves scene information supported by
the observation without reproducing the degradation itself. The available
evidence and safely editable quantities change along the sampling trajectory:
early states permit changes to scene formation but expose only coarse
evidence; intermediate states provide more reliable boundaries while geometry
remains editable; and late states support precise residual measurements but
tolerate only small corrections. We introduce RestoreSteer, a training-free
controller that matches the correction target and magnitude to these sampling
phases. RouteCal redirects early scene formation using observation-supported
structure and coarse appearance; StructAlign corrects persistent geometric
disagreement after reliable boundaries emerge; and ObsRefine optimizes a
bounded late latent residual through the frozen decoder and forward
degradation model. Each stage evaluates bounded candidates before modifying
the sampling state. RestoreSteer requires neither backbone retraining nor a
fixed pseudo-clean target obtained by inverting the observation. Across six
restoration tasks on Qwen-Image-Edit and FLUX.2, RestoreSteer improves PSNR,
SSIM, and LPIPS over native sampling in every evaluated task-backbone
setting. Component ablations further show complementary contributions from the three sampling phases. Our project page is at \url{https://github.com/JinwenRRRR/RestoreSteer}.
\end{abstract}

\section{Introduction}
\label{sec:intro}

Flow matching models learn continuous transports from simple noise to complex image distributions~\citep{lipman2023flow,liu2023rectified}. Recent
image-editing variants make this prior available for restoration through a degraded image and a natural-language instruction~\citep{meng2022sdedit,brooks2023instructpix2pix}. They can reconstruct
realistic texture and semantic content without training a separate network for every corruption. Yet a generative prior answers what an image could
look like, not necessarily what the particular observation supports. During sampling, a model may choose the wrong crop or object layout, preserve
corruption from its condition, or hallucinate details in weakly constrained regions.

These fidelity errors are trajectory dependent. Before coarse content settles, a small structural error can redirect the entire recovery route. In the middle of
sampling, object boundaries become stable enough to compare but remain editable. Near the endpoint, large spatial changes risk disrupting established
content, motivating a focus on residual observation inconsistency. A fixed projection applied at every time ignores this changing controllability.
Conversely, a single endpoint correction offers limited scope for revising a scene layout established earlier in sampling.

Restoration fidelity denotes the preservation of scene
information supported by the degraded observation, rather than pixelwise
reproduction of the degradation itself. Forward-observation consistency
provides an operational criterion: when a restored image is passed through
the degradation model, it should agree with the input within measurement noise
and model uncertainty. Existing diffusion and flow inverse solvers pursue this
consistency using a known degradation operator, its adjoint, or a
pseudoinverse~\citep{chung2023dps,wang2023ddnm,pnpflow2024,
wickremasinghe2025flowsteer}. These methods demonstrate the potential of
pretrained generative priors for solving inverse problems. However, their
extension to general image editors requires handling imperfect observation
models and controlling the effects of operator-based corrections. Real
degradations are often only approximately characterized, and directly
injecting the output of an inverse routine can transmit its artifacts into
the generative trajectory. RestoreSteer therefore treats the observation
model as corrective evidence while leaving the frozen flow prior responsible
for reconstructing content that the observation does not determine.

We address this phase-dependent controllability by framing restoration as adaptive observation control over a frozen flow trajectory. At selected steps, RestoreSteer decodes the current endpoint estimate and compares it to the input via stage-specific evidence: the observation defines unexplained error, while the sampling phase determines which variables to correct. This separation lets the frozen prior reconstruct unobserved content while constraining generation with measured evidence.

This controllability progression motivates three components: \emph{Route Calibration} (RouteCal) redirects early scene formation via observation-supported structure and coarse appearance; \emph{Structural Alignment} (StructAlign) corrects spatial misalignment after boundaries emerge; \emph{Observation Refinement} (ObsRefine) optimizes a bounded latent residual via the frozen decoder and forward degradation model. Their contributions are task-dependent and validated empirically.

All components share a conservative execution rule: bounded, stage-appropriate actions are evaluated before updating the sampling state. RouteCal and StructAlign form proposals using cached velocity. RouteCal scores previews, while StructAlign and ObsRefine verify trial states with fresh queries at the same noise level. Rejected candidates leave the state and prior interventions unchanged.

Our contributions are as follows:
\begin{itemize}[leftmargin=*,nosep]

\item We propose RestoreSteer, a training-free controller that improves
observation-supported restoration fidelity by adapting the correction target
and magnitude along a frozen flow trajectory.

\begingroup
\item We introduce RouteCal, StructAlign, and ObsRefine as stage-specific corrections for early calibration, intermediate structural alignment, and bounded late latent optimization, respectively, together forming a phase-adaptive algorithm that validates each intervention before updating the live sampling state.
\endgroup

\item We separate shared trajectory control from task-specific observation
models and backbone interfaces, enabling training-free transfer across
restoration tasks and flow editors. Experiments on Qwen-Image-Edit and FLUX.2
across six tasks show consistent improvements in reference fidelity and
perceptual similarity over native sampling.

\end{itemize}
\section{Related Work}
\label{sec:related}
\paragraph{Flow matching and rectified-flow editing.}
Flow matching and rectified flow learn vector fields to transport samples between distributions~\citep{lipman2023flow,liu2023rectified}. Conditional editors like Qwen-Image-Edit~\citep{qwenimage2025} and FLUX.2~\citep{flux22025} fuse these priors with image and language conditioning. Pretrained rectified-flow models have also been adapted for real-image inversion and semantic editing~\citep{rout2025semantic,kulikov2025flowedit}, but focus on semantic transformation rather than fidelity to a prescribed degraded observation.

\paragraph{Generative inverse solvers.}
Diffusion-based inverse solvers incorporate measurements through likelihood or
manifold-constrained gradients~\citep{chung2023dps,chung2022mcg}, linear
degradation structure~\citep{kawar2022ddrm,wang2023ddnm}, or pseudo-inverse
guidance~\citep{song2023pigd}. For flow models, D-Flow optimizes source noise
through generation~\citep{benhamu2024dflow}, PnP-Flow alternates data-fidelity
updates and flow-path reprojection~\citep{pnpflow2024}, and FlowSteer applies
operator-aware corrections along sampling~\citep{wickremasinghe2025flowsteer}.

\paragraph{Generative and instruction-guided image restoration.}
Diffusion-based restoration methods adapt pretrained priors through
restoration-specific training, conditioning, or learned enhancement modules
~\citep{wang2023stablesr,lin2024diffbir,wu2024seesr,
yang2024pasd,yu2024supir}. Prompt- and instruction-guided methods learn
task-aware representations for unified restoration
~\citep{potlapalli2023promptir,conde2024instructir,luo2024daclip}.
ResFlow instead learns a continuous reversal of the degradation process from
paired data~\citep{qin2025resflow}.
\section{Background}
\label{sec:background}

\subsection{Frozen flow editor and its current clean prediction}

A conditional flow editor generates an image by evolving a latent state.
Let $y$ denote the degraded input, $q$ the restoration task, and $c_q(y)$
the image-and-instruction condition given to the editor. At sampling step
$k$, the frozen model evaluates its velocity field at the live latent $z_k$:
\begin{equation}
  v_k=v_\theta\!\left(z_k,t(\sigma_k);c_q(y)\right),
  \label{eq:velocity}
\end{equation}
where $\sigma_k$ is the scheduler noise level, $t(\sigma_k)$ converts it to
the model's time convention, and the pretrained parameters $\theta$ remain
fixed. The scheduler uses $v_k$ to advance the actual sampling trajectory.

The same state also provides a prediction of the clean image toward which the
current trajectory is heading:
\begin{equation}
\hat z_{0,k}=F_k(z_k)=P_k(z_k,v_k),
\qquad
\hat x_{0,k}=\mathcal G(\hat z_{0,k}),
\label{eq:endpoint}
\end{equation}
where $P_k$ is the backbone-specific conversion from the current state and
velocity to a clean latent, and $\mathcal G$ is the frozen VAE
decoder~\citep{kingma2014vae,rombach2022latent}.
The map $F_k$ combines a model query at the fixed noise level $\sigma_k$
with this endpoint conversion:
$F_k(z)=P_k(z,v_\theta(z,t(\sigma_k);c_q(y)))$,
without advancing the scheduler.
Under the rectified-flow convention used here,
$P_k(z,v)=z-\sigma_kv$~\citep{liu2023rectified,esser2024rectified}.
We call $\hat x_{0,k}$ the \emph{current clean-image prediction}.
It is the endpoint presently implied by $z_k$, not a separate
completed sampling run.

The distinction between $z_k$ and $\hat z_{0,k}$ is important. The former is
the live state from which generation continues; the latter is a prediction
that can be decoded and inspected before sampling finishes. A useful change
to the predicted endpoint affects the final restoration only after it has been
mapped back to the live state. During controlled sampling, the reference at
step $k$ is always computed from the state arriving at that step, including
all interventions accepted earlier.

\subsection{Observation consistency as corrective evidence}

Restoration assumes that an unknown clean image $x^\star$ produced the input
through a task-dependent degradation process,
\begin{equation}
  y=\mathcal D_q(x^\star;\eta_q)+n,
  \label{eq:forward-model}
\end{equation}
where $\mathcal D_q$ is the forward degradation model, $\eta_q$ contains its
parameters, and $n$ represents measurement noise and unmodeled effects. For
a candidate restoration $x$, we can ask whether degrading it again reproduces
the measured input:
\begin{equation}
  E_q(x;y)=\ell_q\!\left(\mathcal D_q(x;\eta_q),y\right),
  \label{eq:data-fidelity}
\end{equation}
where $\ell_q$ accounts for measurement noise and model uncertainty.
We call $E_q$ the forward-observation error. For example, super-resolution compares the downsampled restoration with the observed LR image.

Different clean images can explain the same observation, while exact
matching can reproduce noise or compensate for model
error~\citep{wang2023ddnm,kawar2022ddrm}.
RestoreSteer therefore uses observation evidence to constrain the
prediction and the frozen prior to recover undetermined content.
The sampling phase determines which evidence guides correction and
how strongly the live state is modified.

\section{Method}
\label{sec:method}

\subsection{Overview: match the correction to the sampling phase}
\label{sec:method-overview}

\begin{algorithm}[t]
\caption{\textbf{RestoreSteer adaptive intervention controllers.}
Each active controller constructs a latent direction, evaluates bounded
trial states, and commits only a candidate satisfying its phase-specific
criteria. Detailed objectives, candidate sets, and thresholds are defined
in the following sections and appendix.}
\label{alg:restoresteer}
\centering
\begingroup
\scriptsize
\setlength{\tabcolsep}{0pt}
\setlength{\jot}{1pt}
\renewcommand{\arraystretch}{1.0}

\newcommand{\RSformula}[1]{%
  \par\vspace{0.5pt}%
  {\centering\(\displaystyle #1\)\par}%
  \vspace{0.5pt}%
}

\begin{tabular}{
@{}p{0.318\linewidth}
@{\hspace{0.018\linewidth}}
p{0.318\linewidth}
@{\hspace{0.018\linewidth}}
p{0.318\linewidth}@{}
}

\colorbox{RSorange!15}{%
  \parbox{\dimexpr\linewidth-2\fboxsep\relax}{%
  \centering\textcolor{RSorange}{\textbf{RouteCal: Early}}}}
&
\colorbox{RSgreen!15}{%
  \parbox{\dimexpr\linewidth-2\fboxsep\relax}{%
  \centering\textcolor{RSgreen}{\textbf{StructAlign: Middle}}}}
&
\colorbox{RSblue!15}{%
  \parbox{\dimexpr\linewidth-2\fboxsep\relax}{%
  \centering\textcolor{RSblue}{\textbf{ObsRefine: Late}}}}
\\[3pt]

\textcolor{RSorange}{\textbf{1. Reference}}\par
Use the cached native velocity:
\RSformula{
\begin{aligned}
h_k^- &= z_k-\sigma_kv_k^-,\\
x_k^{\mathrm{ref}} &= \mathcal G(h_k^-).
\end{aligned}}
&
\textcolor{RSgreen}{\textbf{1. Reference}}\par
Use the cached native velocity:
\RSformula{
\begin{aligned}
h_k^- &= z_k-\sigma_kv_k^-,\\
x_k^{\mathrm{ref}} &= \mathcal G(h_k^-).
\end{aligned}}
&
\textcolor{RSblue}{\textbf{1. Reference}}\par
Use a fresh same-time prediction:
\RSformula{
\begin{aligned}
\hat z_{0,k} &= F_k(z_k),\\
\hat x_{0,k} &= \mathcal G(\hat z_{0,k}).
\end{aligned}}
\\[27pt]

\textcolor{RSorange}{\textbf{2. Direction}}\par
\RSformula{
\begin{aligned}
x_k^p
  &=\mathcal P_q(
    \mathcal W(x_k^{\mathrm{ref}};\phi_k^\star),y),\\
\Delta_k
  &=\mathcal E(x_k^p)-\mathcal E(x_k^{\mathrm{ref}}).
\end{aligned}}
Select \(d_k\) from bounded scalings of \(\Delta_k\) and the
residual-refinement iterates.
&
\textcolor{RSgreen}{\textbf{2. Direction}}\par
\RSformula{
\begin{aligned}
x_k^p
  &=\mathcal P_q(
    \mathcal W(x_k^{\mathrm{ref}};\phi_k^\star),y),\\
\Delta_k
  &=\mathcal E(x_k^p)-\mathcal E(x_k^{\mathrm{ref}}).
\end{aligned}}
Select \(d_k\) from bounded scalings of \(\Delta_k\) and the
residual-refinement iterates.
&
\textcolor{RSblue}{\textbf{2. Direction}}\par
Optimize the bounded residual objective in
Eq.~\ref{eq:rs-late-objective}. The selected eligible Adam iterate
becomes \(d_k\).
\\[1pt]

\textcolor{RSorange}{\textbf{3. Trial}}\par
For each tested live-state coefficient \(c\), form
\RSformula{
\begin{aligned}
z_k' &= z_k+cd_k,\\
x_k^{\mathrm{prev}}
  &=\mathcal G\!\left(
    h_k^-+\frac{c}{1-\sigma_k}d_k
    \right).
\end{aligned}}
&
\textcolor{RSgreen}{\textbf{3. Trial}}\par
Evaluate \(F_k(z_k)\) once. For each tested \(\alpha\), form
\RSformula{
\begin{aligned}
z_k'
  &=z_k+(1-\sigma_k)\alpha d_k,\\
\widetilde x_{0,k}
  &=\mathcal G(F_k(z_k')).
\end{aligned}}
&
\textcolor{RSblue}{\textbf{3. Trial}}\par
For each tested endpoint strength \(\alpha\), form
\RSformula{
\begin{aligned}
z_k'
  &=z_k+(1-\sigma_k)\alpha d_k,\\
\widetilde x_{0,k}
  &=\mathcal G(F_k(z_k')).
\end{aligned}}
\\[34pt]

\textcolor{RSorange}{\textbf{4. Check and commit}}\par
Retain only trials satisfying
\RSformula{
J_{q,k}(x_k^{\mathrm{prev}};y)
\le
J_{q,k}(x_k^{\mathrm{ref}};y)-\epsilon_R.}
If a trial is selected and passes the checks, set
\(z_k\gets z_k'\); otherwise retain \(z_k\).
&
\textcolor{RSgreen}{\textbf{4. Check and commit}}\par
Select a trial using its realized joint score and the applicable
structural and response checks.
If a trial is selected and passes the checks, set
\(z_k\gets z_k'\); otherwise retain \(z_k\).
&
\textcolor{RSblue}{\textbf{4. Check and commit}}\par
Require reduced observation error, bounded structural change, and
retained detail.
If a trial is selected and passes the checks, set
\(z_k\gets z_k'\); otherwise retain \(z_k\).

\end{tabular}

\endgroup
\end{algorithm}

RestoreSteer matches its correction target and magnitude to the sampling
phase: RouteCal redirects early scene formation, StructAlign corrects
intermediate geometric disagreement, and ObsRefine reduces late
forward-observation error. Algorithm~\ref{alg:restoresteer} summarizes
their intervention-step updates. At designated intervention steps after native
scheduler updates, the active controller constructs a bounded correction,
evaluates it, and commits an accepted update; otherwise, sampling continues
from the arriving state. RouteCal uses cached-velocity previews, whereas
StructAlign and ObsRefine verify realized predictions through fresh
same-time model queries. Native sampling then resumes until the final
latent is decoded. Detailed schedules are given in
Appendix~\ref{app:execution}.

\subsection{What the controller measures}
\label{sec:criteria}

The observation contains both useful scene evidence and task-specific
corruption. RestoreSteer therefore does not use raw RGB distance as a single
objective at every phase. Early and middle control require a structural
reading of the input, whereas late control requires the remaining error under
the forward degradation model.

For early and middle control, $L_{\mathrm{stru}}(x;y)$ compares locally
normalized intensity and band responses together with edge magnitude and
orientation. The comparison is weighted by observation-derived edge
reliability and aggregated over spatial regions, with additional emphasis on
the highest-error regions so that a small misaligned object is not hidden by a
large aligned background. The appearance score $A_{q,k}(x;y)$ uses the
task-relevant quantity that remains reliable in the observation: coarse image
content for denoising and deblurring, atmospheric or exposure agreement for
dehazing and low-light restoration, the measured low-resolution image for
super-resolution, and arithmetic grayscale for colorization. After an intervention has
been accepted, $A_{q,k}$ can additionally protect appearance agreement
established by earlier stages. Candidate actions are ranked by
\begin{equation}
  J_{q,k}(x;y)=\frac{L_{\mathrm{stru}}(x;y)}{s_{\mathrm{str}}}
  +\frac{A_{q,k}(x;y)}{s_{\mathrm{app}}},
  \label{eq:joint-stage-score}
\end{equation}
where the positive scales $s_{\mathrm{str}}$ and $s_{\mathrm{app}}$
are fixed from initial reference scores so that neither term
dominates only because of its numerical units.

For late control, $E_q(x;y)$ from Eq.~\ref{eq:data-fidelity}
measures whether the candidate reproduces the observation after
applying the task's forward model. The implementation evaluates
this residual at several spatial scales and ignores magnitudes
below an input-estimated uncertainty floor.

Accordingly, RouteCal and StructAlign rank candidates with $J_{q,k}$,
whereas ObsRefine uses $E_q$ together with structure and
detail-preservation checks. Appendix~\ref{app:observer-details}
provides the exact descriptors and task-specific terms.

\subsection{RouteCal: redirecting early scene formation}
\label{sec:routecal}

Early in sampling, errors in object position and coarse appearance can
propagate through generation, while fine details remain unstable. RouteCal
adjusts the layout and coarse appearance of the current prediction before
sampling proceeds, first aligning predictions to the input, then correcting
appearance differences using task-specific information. At its early
intervention step, RouteCal uses the cached clean-latent reference
\[
h_k^-=z_k-\sigma_kv_k^-,
\qquad
x_k^{\rm ref}=\mathcal G(h_k^-),
\]
where \(v_k^-\) is the velocity cached from the preceding native scheduler
update.

For spatial alignment, we use a coordinate map \(\phi\) that combines
bounded translation, rotation, and scale changes with a smooth local
deformation~\citep{jaderberg2015spatial,ashburner2007fast,
dalca2019unsupervised}. Let \(\mathcal W(x;\phi)\) denote the warped version
of an input image \(x\). We optimize
\begin{equation}
  \min_{\phi}\;
  L_{\mathrm{stru}}\!\left(
    \mathcal W(x_k^{\rm ref};\phi);y
  \right)
  +\lambda_{\mathrm{warp}}R(\phi),
  \label{eq:rs-warp}
\end{equation}
where $R$ penalizes large or rapidly varying deformations, with weight
$\lambda_{\mathrm{warp}}$. Among geometrically valid candidates, we
select the smallest tested warp that retains a prescribed fraction of
the best structural improvement. This limits unnecessary displacement
when the input contains corruption. Denoting the selected map by
$\phi_k^\star$, we obtain the aligned prediction
$x_k^w=\mathcal W(x_k^{\rm ref};\phi_k^\star)$.

Spatial alignment corrects where image content appears, but does not
ensure that its brightness, color, or coarse structure agrees with
the observed scene. The appearance adjustment addresses these remaining
differences before they influence later generation. Because the input
also contains corruption, directly matching its RGB values would
encourage the prediction to reproduce the degradation.

We next adjust the aligned prediction's coarse appearance using
task-specific information from the observation. This includes
coarse intensity and color patterns for denoising and deblurring,
an exposure-adjusted anchor for low-light restoration,
an atmospheric-model restoration estimate for dehazing,
and measured low-resolution or grayscale content for super-resolution
and colorization. These quantities guide the proposal's coarse
appearance while the aligned prediction supplies the image content.
We denote the adjustment by $\mathcal P_q$ and the resulting
image proposal by $x_k^p=\mathcal P_q(x_k^w,y)$.

The proposal describes how we want the current prediction to change;
it is not returned as the restored image. To obtain a correction in
latent space, we encode both the proposal and the original prediction
and take their difference:
\begin{equation}
  \Delta_k=\mathcal E(x_k^p)-\mathcal E(x_k^{\rm ref}),
  \label{eq:rs-routecal-delta}
\end{equation}
where $\mathcal E$ is the frozen VAE encoder. This difference includes
both the spatial alignment and appearance adjustment.

The encoding difference \(\Delta_k\) provides the initial latent direction.
RouteCal evaluates bounded scalings of this direction with \(J_{q,k}\) and
denotes the best initial candidate by \(d_0\). Starting from \(d_0\), it
optimizes an additional bounded residual through the frozen decoder, as
specified in Eq.~\ref{eq:early-residual}. The lowest-scoring candidate among
the bounded scalings and residual-refinement iterates becomes \(d_k\).
Algorithm~\ref{alg:restoresteer} then evaluates the corresponding early
live-state writes through the cached-velocity preview.
Appendix~\ref{app:route-details} gives the tested fractions, refinement
settings, and update bounds.

\subsection{StructAlign: correcting observable and editable geometry}
\label{sec:structalign}

StructAlign begins only after object boundaries have become reliable enough to
compare. At this phase, geometry is no longer merely an uncertain early cue,
but it can still be changed without reconstructing the entire scene. The
controller repeats RouteCal's alignment-appearance-encoding pipeline on
the cached-velocity prediction \(x_k^{\mathrm{ref}}\), using the middle-stage
appearance proposal. It constructs \(d_k\) using RouteCal's bounded
scalings and residual refinement (Eq.~\ref{eq:early-residual}).
The frozen editor then evaluates the unmodified and trial states at
the same noise level. Selection is therefore based on the
geometry and appearance actually predicted after the intervention.

At the second alignment opportunity, a structural update is tested only
when reliable edges in the cached-velocity prediction disagree with the
fixed observation. It is accepted only when the
resulting image prediction reduces the RGB distance to the decoded proposal $\mathcal G(h_k^-+d_k)$ and satisfies the signed edge-agreement criterion.

Changing the live state can also make the editor respond differently from the
requested clean-endpoint change. After an accepted structural update,
StructAlign stores the difference
between the re-evaluated clean latent and the requested endpoint.
At an eligible later step, it uses a bounded negative of
this stored difference to propose a correction to the current endpoint.
The controller tests this correction by querying the editor again
at the same noise level. The update is accepted 
only if the actual endpoint change
better matches the requested correction and the component
orthogonal to the requested direction does not exceed a
prescribed fraction of the total change.
Otherwise, the sampling state is left unchanged.
This step compensates for the editor's response to the earlier update;
it does not construct a new image target.
Appendix~\ref{app:struct-details} provides the correction bound
and response checks.

\subsection{ObsRefine: reducing late forward-observation error}
\label{sec:obsrefine}

Once content and geometry have largely formed, ObsRefine reduces the
remaining observation error by optimizing a bounded residual $\delta$ around
the current clean latent $\hat z_{0,k}$. Prior methods guide diffusion with
measurement gradients~\citep{chung2023dps} or optimize source noise by
differentiating through a flow trajectory~\citep{benhamu2024dflow}.
ObsRefine instead updates only the residual $\delta$ at the current
intervention step through the frozen decoder and forward degradation model,
while keeping
$\hat z_{0,k}$ and all model parameters fixed. We approximately minimize the
following constrained objective:
\begin{equation}
  \begin{aligned}
  \delta_k^\star
  =\arg\min_{\|\delta\|_{\mathrm{rms}}\le r_{\max}}
  \Bigl\{
  E_q\!\left(\mathcal G(\hat z_{0,k}+\delta);y\right)
  +\lambda_z\langle\delta^2\rangle
  +\lambda_x\left\langle
  \left|\mathcal G(\hat z_{0,k}+\delta)-\hat x_{0,k}\right|
  \right\rangle
  \Bigr\},
  \end{aligned}
  \label{eq:rs-late-objective}
\end{equation}
where $\langle\cdot\rangle$ denotes the mean over all tensor
entries. The observation term measures how well the corrected
image reproduces $y$ after applying the forward degradation model.
The second term penalizes the mean squared latent correction,
while the third penalizes the mean absolute image change relative
to the current prediction $\hat x_{0,k}$. The weights $\lambda_z$
and $\lambda_x$ balance these penalties against observation
fidelity. Unlike these soft penalties, the RMS constraint places
an explicit upper bound on the correction magnitude.

We use four to eight Adam iterations~\citep{kingma2015adam} to update
$\delta$, keeping $\hat z_{0,k}$ and all model parameters fixed. Intermediate
iterates are evaluated for observation-error reduction, and the
selected residual becomes the correction direction $d_k$.
We screen scaled residuals for observation-error reduction,
structural consistency, and detail retention. Eligible proposals
are then tested through same-time model queries, and the sampling
state is updated only when the realized prediction passes the
same checks. Appendix~\ref{app:late-details} provides the exact
criteria.

\subsection{Executing a correction in the live sampler}
\label{sec:trajectory-update}

Each phase constructs a clean-latent correction direction $d_k$. For
StructAlign and ObsRefine, a tested endpoint strength $\alpha$ gives
$a_k=\alpha d_k$, which is transported to the live state under rectified-flow
interpolation as
\begin{equation}
  z_k'=z_k+(1-\sigma_k)a_k.
  \label{eq:rs-transport}
\end{equation}
Here $z_k$ is the arriving state and $z_k'$ the trial state. RouteCal instead
writes directly in live-state coordinates,
\begin{equation}
  z_k'=z_k+c d_k,
\end{equation}
equivalent for $\sigma_k<1$ to
$a_k=[c/(1-\sigma_k)]d_k$. Thus, $\alpha$ scales the endpoint correction,
whereas $c$ scales the live-state displacement.

RouteCal evaluates trials with the cached-velocity preview described in
Appendix~\ref{app:route-details}. StructAlign and ObsRefine instead re-query
the frozen editor at the same sampling time:
\begin{equation}
  \widetilde z_{0,k}=F_k(z_k'),
  \qquad
  \widetilde x_{0,k}=\mathcal G(\widetilde z_{0,k}).
  \label{eq:rs-realized-endpoint}
\end{equation}
Because changing $z_k$ also changes the model velocity, the realized endpoint
$\widetilde z_{0,k}$ need not equal the requested
$\hat z_{0,k}+a_k$. These stages therefore accept or reject candidates using
their realized predictions rather than the nominal endpoint proposal alone.

For all three controllers, an accepted trial replaces $z_k$ by $z_k'$;
otherwise the arriving state is retained. The checks apply only at the current
intervention step and do not certify the final output after subsequent flow
steps.

\paragraph{Backbone adaptation.}
\label{sec:backbone-adaptation}
Transferring RestoreSteer to another flow editor changes only its sampling
interface: the mapping between scheduler noise and model time, the endpoint
conversion $P_k$, latent packing, frozen VAE calls, and phase-to-step mapping.
Changing restoration tasks instead changes the observation comparisons, task
proposal, and forward degradation model. The observable-editable phase
division and propose-evaluate-commit interface remain
unchanged; neither type of transfer requires training the backbone or a
restoration adapter.

\section{Experiments}
\label{sec:experiments}

We evaluate whether phase-adaptive observation control improves restoration
fidelity over native sampling, whether these gains transfer across frozen flow
editors and restoration tasks, and how the three control phases contribute.
The evaluation uses two frozen editors and six restoration tasks; no backbone
or restoration adapter is trained.

\subsection{Experimental setup}

\paragraph{Datasets.}
We construct a fixed benchmark of 300 input-reference pairs, with 50 pairs
per task. Denoising uses CBSD68 images with additive Gaussian noise
(\(\sigma=25\), 8-bit scale). Dehazing uses 25 indoor and 25 outdoor pairs from
RESIDE SOTS~\citep{li2019reside}. Low-light restoration uses the REED test
split~\citep{wang2025reed}, pairing each \(-3\)EV image with its normal-exposure
counterpart. Super-resolution uses \(\times4\) camera-captured pairs from
RealSR V3~\citep{cai2019realsr}, and deblurring uses blurred-sharp frame pairs
from GoPro~\citep{nah2017deep}. For colorization, we form grayscale inputs from
50 FlowSteer100 images~\citep{wickremasinghe2025flowsteer}. Dataset sources,
subset construction, and preprocessing are documented in
Appendix~\ref{app:exp-data}.

\paragraph{Backbones and competing methods.}
We compare native sampling, PnP-Flow~\citep{pnpflow2024},
FlowSteer~\citep{wickremasinghe2025flowsteer}, and RestoreSteer on
Qwen-Image-Edit-2511 and FLUX.2-klein-base-9B, with frozen editors
and VAEs. Both baselines are adapted to conditional latent space
while preserving their published update procedures. We extend their
original task configurations to dehazing and low light using
atmospheric scattering and illumination models, respectively.
Within each backbone, methods share inputs, instructions, output
sizes, and evaluation metrics. Adaptation details appear in Appendix~\ref{app:exp-baselines}.

\paragraph{Evaluation and implementation.}
We report mean per-image RGB PSNR, SSIM~\citep{wang2004ssim}, and AlexNet
LPIPS~\citep{zhang2018lpips}. PSNR and SSIM measure pixel-level and structural
fidelity to the paired clean reference, while LPIPS measures perceptual feature
distance. Together, these metrics test whether stronger reconstruction
fidelity is accompanied by improved rather than degraded perceptual
similarity. We average each metric over the 50 images in the corresponding task.
Native sampling and the trajectory controllers use 40 steps on Qwen and
50 on FLUX.2. PnP-Flow uses its separate 100-iteration schedule with five
noise samples per iteration. RestoreSteer places RouteCal early, StructAlign
in the middle, and ObsRefine at eight late intervention steps, with the indices
adapted to each backbone's schedule. Implementation settings, recorded inference times, and evaluation
  protocols are detailed in Appendices~\ref{app:exp-settings},
  \ref{app:inference-time}, and~\ref{app:exp-records}, respectively.

\subsection{Quantitative comparison}

\begin{figure}[t]
\centering
\includegraphics[width=0.9\linewidth]{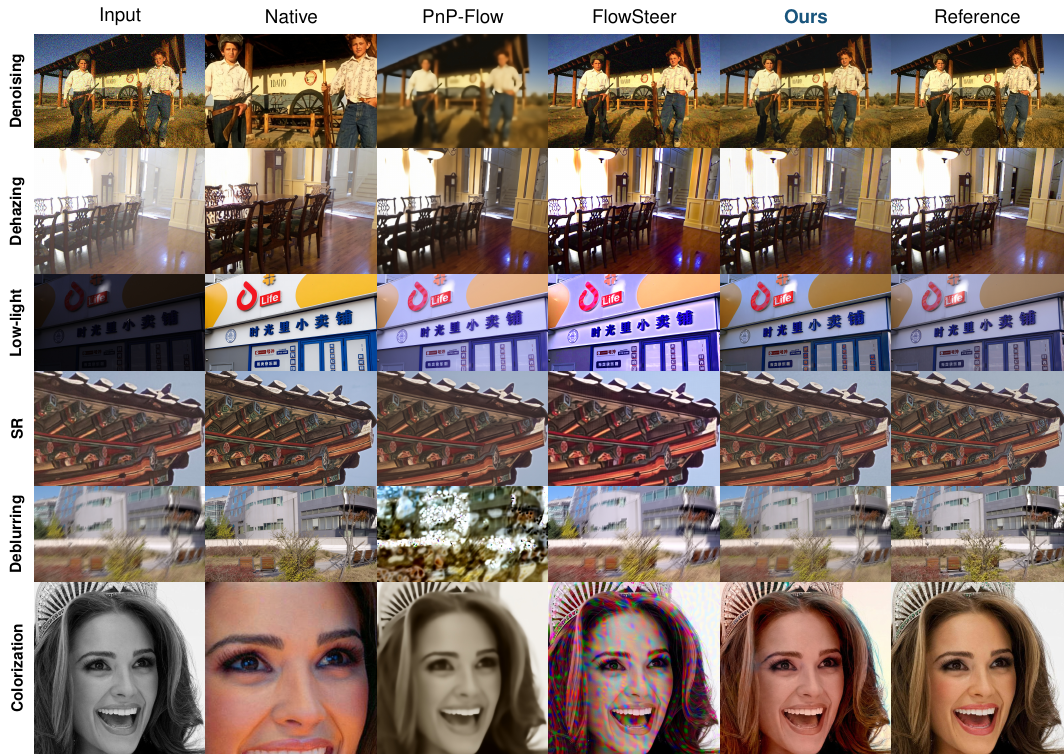}
\caption{\textbf{Qualitative comparison across six restoration tasks.}
Rows show denoising, dehazing, low-light restoration, super-resolution,
deblurring, and colorization, from top to bottom. Columns show the
shared input, native editor, PnP-Flow, FlowSteer, Ours (RestoreSteer),
and paired reference. All examples use Qwen-Image-Edit.
Saved final outputs are assembled without additional restoration
or contrast adjustment, preserving their aspect ratios.}
\label{fig:exp-qualitative}
\end{figure}

\begin{table}[!htbp]
\centering
\begingroup
\caption{Six-task restoration comparison, 50 images/task for every method. Red and blue bold values indicate the best and second-best results within each backbone, respectively.
The prefix $+$ applies the listed method to the frozen editor;
baseline adaptations are detailed in Appendix~\ref{app:exp-baselines}.}
\label{tab:main}
\begingroup
\setlength{\tabcolsep}{1pt}
\renewcommand{\arraystretch}{1.10}
\resizebox{\linewidth}{!}{%
\begin{tabular}{@{}l*{18}{r}@{}}
\toprule
Method & \multicolumn{3}{c}{Denoising} & \multicolumn{3}{c}{Dehazing} & \multicolumn{3}{c}{Low light} & \multicolumn{3}{c}{Super-resolution} & \multicolumn{3}{c}{Deblurring} & \multicolumn{3}{c}{Colorization} \\
\cmidrule(lr){2-4}\cmidrule(lr){5-7}\cmidrule(lr){8-10}\cmidrule(lr){11-13}\cmidrule(lr){14-16}\cmidrule(lr){17-19}
 & \shortstack{PSNR$\uparrow$} & \shortstack{SSIM$\uparrow$} & \shortstack{LPIPS$\downarrow$} & \shortstack{PSNR$\uparrow$} & \shortstack{SSIM$\uparrow$} & \shortstack{LPIPS$\downarrow$} & \shortstack{PSNR$\uparrow$} & \shortstack{SSIM$\uparrow$} & \shortstack{LPIPS$\downarrow$} & \shortstack{PSNR$\uparrow$} & \shortstack{SSIM$\uparrow$} & \shortstack{LPIPS$\downarrow$} & \shortstack{PSNR$\uparrow$} & \shortstack{SSIM$\uparrow$} & \shortstack{LPIPS$\downarrow$} & \shortstack{PSNR$\uparrow$} & \shortstack{SSIM$\uparrow$} & \shortstack{LPIPS$\downarrow$} \\
\midrule
\multicolumn{19}{l}{\textbf{Qwen-Image-Edit}} \\
Native & 15.15 & 0.335 & 0.408 & 13.06 & 0.360 & 0.475 & 13.54 & 0.446 & 0.314 & 17.19 & 0.452 & \textcolor{blue}{\textbf{0.356}} & 18.39 & 0.482 & \textcolor{blue}{\textbf{0.284}} & 10.58 & 0.261 & 0.760 \\
+ PnP-Flow & 23.75 & 0.572 & 0.637 & \textcolor{blue}{\textbf{17.67}} & 0.725 & 0.327 & \textcolor{blue}{\textbf{15.14}} & 0.632 & \textcolor{blue}{\textbf{0.278}} & \textcolor{red}{\textbf{25.68}} & \textcolor{red}{\textbf{0.691}} & 0.396 & 13.53 & 0.360 & 0.761 & \textcolor{red}{\textbf{22.56}} & \textcolor{red}{\textbf{0.700}} & \textcolor{blue}{\textbf{0.619}} \\
+ FlowSteer & \textcolor{red}{\textbf{25.47}} & \textcolor{red}{\textbf{0.711}} & \textcolor{red}{\textbf{0.262}} & 17.01 & \textcolor{blue}{\textbf{0.737}} & \textcolor{blue}{\textbf{0.197}} & 13.89 & \textcolor{blue}{\textbf{0.680}} & 0.282 & 19.39 & 0.543 & 0.647 & \textcolor{blue}{\textbf{19.23}} & \textcolor{blue}{\textbf{0.625}} & 0.383 & 16.86 & 0.471 & 0.671 \\
+ Ours & \textcolor{blue}{\textbf{24.64}} & \textcolor{blue}{\textbf{0.687}} & \textcolor{blue}{\textbf{0.339}} & \textcolor{red}{\textbf{19.40}} & \textcolor{red}{\textbf{0.770}} & \textcolor{red}{\textbf{0.180}} & \textcolor{red}{\textbf{17.50}} & \textcolor{red}{\textbf{0.684}} & \textcolor{red}{\textbf{0.272}} & \textcolor{blue}{\textbf{24.89}} & \textcolor{blue}{\textbf{0.679}} & \textcolor{red}{\textbf{0.286}} & \textcolor{red}{\textbf{24.52}} & \textcolor{red}{\textbf{0.731}} & \textcolor{red}{\textbf{0.255}} & \textcolor{blue}{\textbf{19.36}} & \textcolor{blue}{\textbf{0.631}} & \textcolor{red}{\textbf{0.397}} \\
\midrule
\multicolumn{19}{l}{\textbf{FLUX.2}} \\
Native & 17.51 & \textcolor{blue}{\textbf{0.632}} & \textcolor{blue}{\textbf{0.232}} & 14.03 & 0.602 & 0.332 & 15.19 & \textcolor{blue}{\textbf{0.708}} & \textcolor{blue}{\textbf{0.250}} & 15.13 & 0.389 & \textcolor{blue}{\textbf{0.420}} & 18.08 & 0.497 & \textcolor{blue}{\textbf{0.361}} & \textcolor{blue}{\textbf{18.10}} & \textcolor{blue}{\textbf{0.669}} & \textcolor{blue}{\textbf{0.286}} \\
+ PnP-Flow & 20.45 & 0.475 & 0.776 & \textcolor{blue}{\textbf{18.06}} & 0.689 & 0.426 & \textcolor{blue}{\textbf{17.56}} & 0.653 & 0.330 & \textcolor{blue}{\textbf{20.90}} & \textcolor{blue}{\textbf{0.502}} & 0.495 & \textcolor{blue}{\textbf{18.45}} & \textcolor{blue}{\textbf{0.550}} & 0.627 & 13.91 & 0.477 & 0.785 \\
+ FlowSteer & \textcolor{blue}{\textbf{20.83}} & 0.503 & 0.420 & 16.55 & \textcolor{blue}{\textbf{0.700}} & \textcolor{blue}{\textbf{0.192}} & 14.62 & 0.653 & 0.304 & 12.15 & 0.105 & 1.142 & 15.73 & 0.251 & 0.886 & 11.77 & 0.258 & 0.691 \\
+ Ours & \textcolor{red}{\textbf{25.80}} & \textcolor{red}{\textbf{0.783}} & \textcolor{red}{\textbf{0.174}} & \textcolor{red}{\textbf{19.80}} & \textcolor{red}{\textbf{0.803}} & \textcolor{red}{\textbf{0.135}} & \textcolor{red}{\textbf{18.40}} & \textcolor{red}{\textbf{0.784}} & \textcolor{red}{\textbf{0.189}} & \textcolor{red}{\textbf{21.13}} & \textcolor{red}{\textbf{0.549}} & \textcolor{red}{\textbf{0.350}} & \textcolor{red}{\textbf{21.10}} & \textcolor{red}{\textbf{0.576}} & \textcolor{red}{\textbf{0.312}} & \textcolor{red}{\textbf{24.61}} & \textcolor{red}{\textbf{0.887}} & \textcolor{red}{\textbf{0.164}} \\
\bottomrule
\end{tabular}%
}
\endgroup
\endgroup
\end{table}

Table~\ref{tab:main} shows RestoreSteer consistently improves PSNR, SSIM, and LPIPS over native sampling across all six tasks on both backbones without retraining. Simultaneous PSNR/SSIM gains indicate higher reference fidelity, while lower LPIPS confirms improved perceptual similarity, not just reduced pixel error.
On Qwen, RestoreSteer outperforms FlowSteer on all metrics for dehazing, super-resolution, deblurring, and colorization, with notable PSNR gains for super-resolution and deblurring. Versus PnP-Flow, it improves all metrics on denoising, dehazing, low-light restoration, and deblurring, and achieves lower LPIPS across all six tasks, highlighting superior perceptual fidelity.

On FLUX.2, RestoreSteer surpasses both FlowSteer and PnP-Flow on all
18 task-metric combinations.

\begingroup
\paragraph{FlowSteer on FLUX.2.}
FlowSteer corrects images decoded from the current noisy latent, whereas
RestoreSteer corrects the predicted clean endpoint. At the same reference
intervention ratios, FLUX.2 has higher scheduler $\sigma$ than Qwen.
For SR, for example, enforcing consistency between a downsampled,
still-noisy prediction and the observed LR image can introduce artifacts.
Intervention noise thus contributes to the weaker FLUX.2 transfer,
consistent with FlowSteer's noise-sensitivity
analysis~\citep{wickremasinghe2025flowsteer}. Changing only its intervention
windows to Qwen-reference $\sigma$ improves mean PSNR and SSIM on all six
FLUX.2 tasks, but RestoreSteer still achieves higher mean PSNR and SSIM
and lower mean LPIPS on every task. These Qwen-derived windows differ
from FlowSteer's published intervention settings. We therefore retain
the reference configuration in Table~\ref{tab:main} and report the
adjusted comparison, noise levels, and executed steps in
Appendix~\ref{app:flowsteer-noise}.
\endgroup

\subsection{Qualitative comparison}

Figure~\ref{fig:exp-qualitative} illustrates spatial, appearance, and
detail recovery across six tasks. RestoreSteer retains more clothing
and building detail than PnP-Flow in denoising, and better preserves
the reference dining-room layout than native Qwen in dehazing.
For low light, it restores storefront visibility with brightness
and colors closer to the reference than the brighter native output.

In super-resolution, RestoreSteer better preserves roof geometry
than FlowSteer. In deblurring, it recovers clearer building boundaries
and vegetation than PnP-Flow while maintaining scene composition.
For colorization, it preserves the portrait framing altered by native
Qwen and produces plausible colors without FlowSteer's strong
color artifacts.

\begin{figure}[t]
  \centering
  \includegraphics[width=0.9\linewidth]{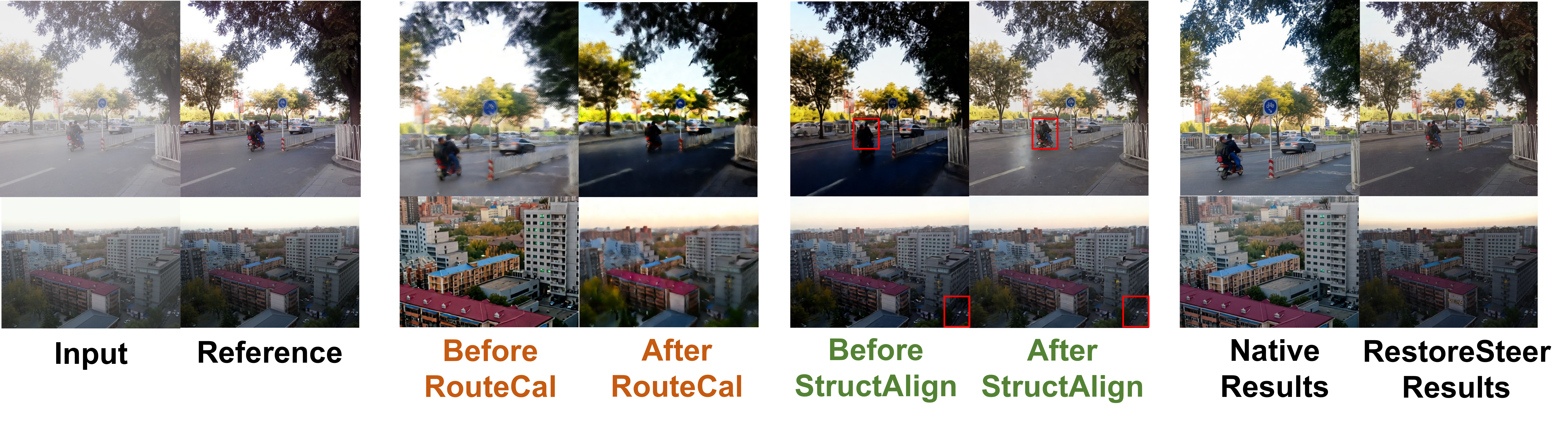}
  \caption{\textbf{Corrections at RouteCal and StructAlign intervention steps.}
  Each row shows one restoration example. From left to right: input,
  reference, predictions before and after RouteCal, predictions before
  and after StructAlign, and final outputs of the native editor and
  RestoreSteer. Red boxes highlight local structural changes.}
  \label{fig:phase-corrections}
\end{figure}

\paragraph{Phase-specific corrections.}
Figure~\ref{fig:phase-corrections} illustrates the intermediate effects of
RouteCal and StructAlign by showing clean endpoint predictions before
and after each intervention, rather than only the final restoration.
RouteCal produces broader changes to scene formation and coarse appearance
at the early intervention step, whereas StructAlign makes more localized
geometric corrections after object boundaries have become reliable, as indicated by
the highlighted regions. The final columns show the corresponding
restoration outputs.

\subsection{Component ablation}

We individually remove RouteCal, StructAlign, or ObsRefine from the Qwen configuration, holding images, seeds, and remaining settings fixed; Table~\ref{tab:ablation} compares the full controller with the three two-component variants.
Removing StructAlign reduces PSNR and SSIM on all six tasks;
removing ObsRefine lowers PSNR on all six and SSIM on five. Removing
RouteCal lowers PSNR on five tasks, while its removal improves low-light
restoration. The full controller achieves the highest PSNR on five tasks,
showing complementary, task-dependent contributions.

\begin{table}[!htbp]
\centering
\begingroup
\caption{Qwen component ablations.
Only the named component is removed; other settings are unchanged.
Red and blue bold values indicate the best and second-best results for each metric.}
\label{tab:ablation}
\begingroup
\setlength{\tabcolsep}{1pt}
\renewcommand{\arraystretch}{1}
\resizebox{\linewidth}{!}{%
\begin{tabular}{@{}l*{18}{r}@{}}
\toprule
Method & \multicolumn{3}{c}{Denoising} & \multicolumn{3}{c}{Dehazing} & \multicolumn{3}{c}{Low light} & \multicolumn{3}{c}{Super-resolution} & \multicolumn{3}{c}{Deblurring} & \multicolumn{3}{c}{Colorization} \\
\cmidrule(lr){2-4}\cmidrule(lr){5-7}\cmidrule(lr){8-10}\cmidrule(lr){11-13}\cmidrule(lr){14-16}\cmidrule(lr){17-19}
 & \shortstack{PSNR$\uparrow$} & \shortstack{SSIM$\uparrow$} & \shortstack{LPIPS$\downarrow$} & \shortstack{PSNR$\uparrow$} & \shortstack{SSIM$\uparrow$} & \shortstack{LPIPS$\downarrow$} & \shortstack{PSNR$\uparrow$} & \shortstack{SSIM$\uparrow$} & \shortstack{LPIPS$\downarrow$} & \shortstack{PSNR$\uparrow$} & \shortstack{SSIM$\uparrow$} & \shortstack{LPIPS$\downarrow$} & \shortstack{PSNR$\uparrow$} & \shortstack{SSIM$\uparrow$} & \shortstack{LPIPS$\downarrow$} & \shortstack{PSNR$\uparrow$} & \shortstack{SSIM$\uparrow$} & \shortstack{LPIPS$\downarrow$} \\
\midrule
w/o ObsRefine & 22.32 & 0.610 & 0.333 & 18.74 & \textcolor{blue}{\textbf{0.741}} & \textcolor{blue}{\textbf{0.190}} & 14.45 & 0.581 & 0.302 & 23.95 & \textcolor{blue}{\textbf{0.657}} & 0.296 & \textcolor{blue}{\textbf{23.80}} & \textcolor{blue}{\textbf{0.708}} & 0.226 & 18.58 & \textcolor{blue}{\textbf{0.632}} & \textcolor{red}{\textbf{0.365}} \\
w/o StructAlign & 19.42 & 0.467 & \textcolor{blue}{\textbf{0.332}} & 15.00 & 0.477 & 0.361 & 15.32 & 0.580 & \textcolor{blue}{\textbf{0.267}} & 21.60 & 0.589 & \textcolor{red}{\textbf{0.274}} & 22.67 & 0.662 & \textcolor{blue}{\textbf{0.225}} & 13.64 & 0.357 & 0.734 \\
w/o RouteCal & \textcolor{blue}{\textbf{24.40}} & \textcolor{blue}{\textbf{0.682}} & \textcolor{red}{\textbf{0.284}} & \textcolor{blue}{\textbf{18.83}} & 0.740 & 0.211 & \textcolor{red}{\textbf{18.06}} & \textcolor{red}{\textbf{0.700}} & \textcolor{red}{\textbf{0.233}} & \textcolor{blue}{\textbf{24.05}} & 0.646 & \textcolor{blue}{\textbf{0.282}} & 23.49 & 0.688 & \textcolor{red}{\textbf{0.218}} & \textcolor{blue}{\textbf{18.92}} & \textcolor{red}{\textbf{0.637}} & \textcolor{blue}{\textbf{0.386}} \\
Full RestoreSteer & \textcolor{red}{\textbf{24.64}} & \textcolor{red}{\textbf{0.687}} & 0.339 & \textcolor{red}{\textbf{19.40}} & \textcolor{red}{\textbf{0.770}} & \textcolor{red}{\textbf{0.180}} & \textcolor{blue}{\textbf{17.50}} & \textcolor{blue}{\textbf{0.684}} & 0.272 & \textcolor{red}{\textbf{24.89}} & \textcolor{red}{\textbf{0.679}} & 0.286 & \textcolor{red}{\textbf{24.52}} & \textcolor{red}{\textbf{0.731}} & 0.255 & \textcolor{red}{\textbf{19.36}} & 0.631 & 0.397 \\
\bottomrule
\end{tabular}%
}
\endgroup
\endgroup
\end{table}

\begingroup
\paragraph{Module order.}
With all three modules active, we exchange their order while retaining
their correction rules, strengths, and optimization limits.
Table~\ref{tab:phase-ablation} compares three pairwise swaps on Qwen SR
and dehazing; the original order gives the best PSNR, SSIM, and LPIPS
on both tasks.

\paragraph{Operation-level ablations.}
Table~\ref{tab:operation-ablation} removes spatial warping, appearance
proposals, or proposal refinement while retaining the schedule, inputs, observation model, and late ObsRefine optimization.
Appearance proposals have the largest PSNR/SSIM effect on both tasks.
\endgroup

\begin{table}[!htbp]
\centering
\begingroup
\setlength{\tabcolsep}{1.5pt}
\renewcommand{\arraystretch}{1.0}
\begin{minipage}[t]{0.49\linewidth}
\vspace{0pt}
\centering
\scriptsize
\caption{\footnotesize Qwen module-order ablations. 
R/S/O: RouteCal/StructAlign/ObsRefine.
Cells: PSNR$\uparrow$/SSIM$\uparrow$/LPIPS$\downarrow$; bold marks the best.}
\label{tab:phase-ablation}
\begin{tabular*}{\linewidth}{@{\extracolsep{\fill}}lrr@{}}
\toprule
Order & SR & Dehazing \\
\midrule
R $\to$ S $\to$ O (orig.) & \textbf{24.89}/\textbf{0.679}/\textbf{0.286} & \textbf{19.40}/\textbf{0.770}/\textbf{0.180} \\
S $\to$ R $\to$ O & 24.61/0.672/0.295 & 18.08/0.692/0.243 \\
R $\to$ O $\to$ S & 24.84/0.654/0.323 & 18.60/0.749/0.185 \\
O $\to$ S $\to$ R & 24.76/0.651/0.343 & 19.12/0.753/0.189 \\
\bottomrule
\end{tabular*}
\end{minipage}\hfill
\begin{minipage}[t]{0.49\linewidth}
\vspace{0pt}
\centering
\scriptsize
\caption{\footnotesize Operation ablations on Qwen, 50 images/task. Cells: PSNR$\uparrow$/SSIM$\uparrow$/LPIPS$\downarrow$.
Full is the matched control; bold marks the best value.}
\label{tab:operation-ablation}
\begin{tabular*}{\linewidth}{@{\extracolsep{\fill}}lrr@{}}
\toprule
Variant & SR & Dehazing \\
\midrule
Full & \textbf{24.89}/\textbf{0.679}/\textbf{0.286} & \textbf{19.40}/\textbf{0.770}/0.180 \\
w/o spatial warp & 23.80/0.631/0.290 & 19.23/0.768/\textbf{0.174} \\
w/o appearance & 21.76/0.627/0.308 & 16.25/0.545/0.436 \\
w/o proposal refine. & 24.76/0.675/0.288 & 19.35/0.769/0.180 \\
\bottomrule
\end{tabular*}
\end{minipage}
\endgroup
\end{table}

\begingroup
\paragraph{Comparable-runtime comparison.}
We compare the full controller with longer native sampling and uniformly
spaced observation refinement on Qwen to examine whether these simpler
uses of additional computation can reproduce its restoration gains.
Native-80 increases native sampling from 40 to 80 steps, while Uniform-12
applies ObsRefine alone at twelve uniformly spaced steps, retaining its
loss, checks, and optimization limits with an interpolated strength
sequence. Table~\ref{tab:common-guidance} compares these alternatives at similar measured runtime.
The full controller achieves higher PSNR and SSIM on all three tasks,
showing that neither longer sampling nor repeated ObsRefine alone
reproduces its gains within a comparable inference budget.
\endgroup

\subsection{Computational cost}
\begingroup
Table~\ref{tab:main-efficiency} compares runtime and peak allocated memory.
RestoreSteer is slower than Native and FlowSteer but faster than PnP-Flow.
Its overhead comes from VAE decoding, Adam-based decoder backward passes,
and selected backbone evaluations. Table~\ref{tab:common-guidance} reports
separately measured budget controls; Appendix~\ref{app:inference-time} provides full
runtime, model-evaluation, and six-task memory results.
\endgroup

\begin{table}[!htbp]
\centering
\begingroup
\setlength{\tabcolsep}{1pt}
\renewcommand{\arraystretch}{1.0}
\begin{minipage}[t]{0.485\linewidth}
\vspace{0pt}
\centering
\scriptsize
\caption{\footnotesize Run time costs. Time: s/image; Mem: peak CUDA-allocated memory in GiB.
Bold marks the minimum time within each model and task.}
\label{tab:main-efficiency}
\newsavebox{\costmetricbox}
\sbox{\costmetricbox}{\shortstack[l]{Time\\Mem.}}
\newcommand{\costname}[1]{%
  \raisebox{\dimexpr0.5\ht\costmetricbox-0.5\height+0.5\depth\relax}{#1}}
\resizebox{\linewidth}{!}{%
\begin{tabular}{@{}lllrrrr@{}}
\toprule
Model & Method & Metric & Haze & Low light & SR & Blur \\
\midrule
\costname{\textbf{Qwen}} & \costname{Native} & \shortstack[l]{Time\\Mem} & \shortstack[r]{\textbf{51.46}\\55.79} & \shortstack[r]{\textbf{91.02}\\57.93} & \shortstack[r]{\textbf{86.91}\\57.91} & \shortstack[r]{\textbf{83.76}\\57.45} \\
\noalign{\vskip1pt}\cline{4-7}\noalign{\vskip1pt}
 & \costname{PnP-Flow} & \shortstack[l]{Time\\Mem} & \shortstack[r]{666.02\\57.44} & \shortstack[r]{1179.58\\71.17} & \shortstack[r]{1142.73\\71.04} & \shortstack[r]{1094.10\\69.13} \\
\noalign{\vskip1pt}\cline{4-7}\noalign{\vskip1pt}
 & \costname{FlowSteer} & \shortstack[l]{Time\\Mem} & \shortstack[r]{56.62\\55.79} & \shortstack[r]{106.21\\57.94} & \shortstack[r]{88.99\\57.91} & \shortstack[r]{92.56\\57.45} \\
\noalign{\vskip1pt}\cline{4-7}\noalign{\vskip1pt}
 & \costname{RestoreSteer} & \shortstack[l]{Time\\Mem} & \shortstack[r]{99.04\\57.50} & \shortstack[r]{200.04\\71.40} & \shortstack[r]{178.73\\71.24} & \shortstack[r]{168.69\\69.31} \\
\noalign{\vskip1pt}\cline{4-7}\noalign{\vskip1pt}
\costname{\textbf{FLUX.2}} & \costname{Native} & \shortstack[l]{Time\\Mem} & \shortstack[r]{\textbf{73.35}\\17.60} & \shortstack[r]{\textbf{138.03}\\19.48} & \shortstack[r]{\textbf{94.65}\\19.46} & \shortstack[r]{\textbf{134.55}\\19.20} \\
\noalign{\vskip1pt}\cline{4-7}\noalign{\vskip1pt}
 & \costname{PnP-Flow} & \shortstack[l]{Time\\Mem} & \shortstack[r]{265.68\\19.55} & \shortstack[r]{1034.84\\28.76} & \shortstack[r]{527.21\\28.67} & \shortstack[r]{909.34\\27.39} \\
\noalign{\vskip1pt}\cline{4-7}\noalign{\vskip1pt}
 & \costname{FlowSteer} & \shortstack[l]{Time\\Mem} & \shortstack[r]{75.43\\17.60} & \shortstack[r]{167.15\\19.49} & \shortstack[r]{100.43\\19.47} & \shortstack[r]{141.75\\19.20} \\
\noalign{\vskip1pt}\cline{4-7}\noalign{\vskip1pt}
 & \costname{RestoreSteer} & \shortstack[l]{Time\\Mem} & \shortstack[r]{104.77\\19.61} & \shortstack[r]{272.41\\28.99} & \shortstack[r]{278.74\\28.88} & \shortstack[r]{261.31\\27.58} \\
\bottomrule
\end{tabular}
}
\end{minipage}\hfill
\begin{minipage}[t]{0.485\linewidth}
\vspace{0pt}
\centering
\scriptsize
\caption{\footnotesize Qwen quality and controlled-comparison time,
50 images/task. Bold marks the best value.}
\label{tab:common-guidance}
\begin{tabular}{@{}llrrrr@{}}
\toprule
Task & Method & PSNR$\uparrow$ & SSIM$\uparrow$ & LPIPS$\downarrow$ & s/img$\downarrow$ \\
\midrule
Haze & Native-40 & 13.06 & 0.360 & 0.475 & \textbf{52.28} \\
Haze & Native-80 & 13.15 & 0.360 & 0.468 & 104.10 \\
Haze & Uniform-12 & 14.56 & 0.403 & 0.456 & 102.26 \\
Haze & RestoreSteer & \textbf{19.40} & \textbf{0.770} & \textbf{0.180} & 105.94 \\
\midrule
Low light & Native-40 & 13.54 & 0.446 & 0.314 & \textbf{90.86} \\
Low light & Native-80 & 13.58 & 0.457 & 0.313 & 180.57 \\
Low light & Uniform-12 & 16.28 & 0.568 & \textbf{0.253} & 209.70 \\
Low light & RestoreSteer & \textbf{17.50} & \textbf{0.684} & 0.272 & 199.58 \\
\midrule
SR & Native-40 & 17.19 & 0.452 & 0.356 & \textbf{86.70} \\
SR & Native-80 & 17.09 & 0.448 & 0.364 & 172.46 \\
SR & Uniform-12 & 18.92 & 0.490 & 0.342 & 188.62 \\
SR & RestoreSteer & \textbf{24.89} & \textbf{0.679} & \textbf{0.286} & 181.45 \\
\bottomrule
\end{tabular}
\end{minipage}
\endgroup
\end{table}

\section{Conclusion}
\label{sec:conclusion}

We present RestoreSteer, a training-free, phase-adaptive controller for
faithful image restoration with frozen flow editors. RestoreSteer improves
observation-supported restoration fidelity by matching early scene
calibration, intermediate structural alignment, and late residual refinement
to the evidence and editability available along the sampling trajectory.
Each component evaluates bounded corrections before modifying the live state,
allowing the frozen generative prior to recover uncertain content while
constraining scene properties supported by the observation. Experiments across
six tasks and two backbones show consistent improvements in PSNR, SSIM, and
LPIPS without retraining. Component ablations confirm the central roles of
intermediate alignment and late refinement, together with the task-dependent
benefits of early calibration.

\clearpage
\section*{AI Assistance Disclosure}

We used large language models to assist with language polishing and limited bibliographic search. They were not used to design the methodology, generate experimental data, or determine the reported results and conclusions. All AI-assisted material was carefully reviewed, verified, and revised by the authors.
\subsubsection*{Acknowledgments}

This work was supported by the National Natural Science
Foundation of China (Grant No. 62402211) and the Natural
Science Foundation of Jiangsu Province (Grant No. BK20241248).

\bibliography{iclr2027_conference}
\bibliographystyle{iclr2027_conference}

\clearpage
\appendix

\section{Controller details}
\label{app:details}

These definitions expand the Method section and describe the selected
controller configuration. All losses are inference-time criteria;
ground truth is used only for evaluation.

\subsection{Observation and structure observers}
\label{app:observer-details}

\paragraph{Late observation objective.}
Let $\widehat\eta_q(y)$ denote fixed input-derived degradation parameters
and $\Pi_s$ area average pooling by factors
$s\in\mathcal S=\{1,2,4\}$. With $[b]_+=\max(b,0)$ and
$\rho(a)=\sqrt{a^2+10^{-6}}-10^{-3}$~\citep{charbonnier1994two,barron2019general}, define
\begin{equation}
\begin{aligned}
 r_s(x;y)&=\Pi_s(\mathcal D_q(x;\widehat\eta_q(y)))-\Pi_s(y),\\
 E_q(x;y)&=\frac1{|\mathcal S|}\sum_{s\in\mathcal S}
 \left\langle\rho\!\left(
 \frac{[|r_s(x;y)|-u(y)]_+}{u(y)}\right)\right\rangle.
\end{aligned}
\label{eq:rs-observation}
\end{equation}
Here $\langle\cdot\rangle$ averages all tensor entries. To estimate the
uncertainty floor, use arithmetic grayscale $\bar Y(y)$ and the
reflection-padded $3\times3$ box average $\mathcal B_3$:
\begin{equation}
 h_y=\bar Y(y)-\mathcal B_3\bar Y(y),\qquad
 u(y)=\operatorname{clip}_{[0.01,0.20]}
 \frac{\operatorname{median}_p|h_y(p)-\operatorname{median}_{p'}h_y(p')|}
      {0.67448975}.
\label{eq:rs-uncertainty-floor}
\end{equation}
This scalar is shared across scales and fixed during optimization.
Images are converted to $[0,1]$ and clipped before applying the forward
map. The six maps and their parameter estimates are specified in
Appendix~\ref{app:task-operators}. These models are proxies for the
benchmark degradations; the dead zone tolerates small residuals but does
not remove model mismatch. No inverse image target enters this objective.

\paragraph{Regional structure.}
The descriptor $C$ contains normalized intensity and band responses;
$M$ and $g$ are normalized edge magnitude and stabilized gradient
direction, and $w_y$ is an input-reliability weight. Their construction
is given in Appendix~\ref{app:structure-construction}.
At a pixel $p$, define
\begin{equation}
\begin{split}
 d_p=w_y(p)\biggl[&\frac1{n_C}\sum_{j=1}^{n_C}
       \rho_c(C_j(x)_p-C_j(y)_p)
       +\lambda_m\rho_c(M(x)_p-M(y)_p)\\
       &+\lambda_g(1-g(x)_p^\top g(y)_p)
                 \{M(x)_p+M(y)_p\}/2\biggr],
\end{split}
\label{eq:rs-structure-descriptor}
\end{equation}
where $n_C=2$, $\rho_c(a)=\sqrt{a^2+10^{-6}}$,
$\lambda_m=0.35$, and $\lambda_g=0.1$.
With $\bar d_i$ denoting the mean in region $i$, the score is
\begin{equation}
 L_{\mathrm{stru}}(x;y)=\frac1N\sum_{i=1}^N\bar d_i
       +\frac1{|\mathcal H|}\sum_{i\in\mathcal H}\bar d_i.
\label{eq:rs-region-energy}
\end{equation}
The grid has $9\times16$ regions and $\mathcal H$ contains its
highest-error 20\% (rounded to 29 regions). No additional border term
is used in the selected configuration.

\paragraph{Early/middle appearance score.}
RouteCal and StructAlign combine $L_{\mathrm{stru}}$ with an appearance
score $A_{q,k}$, as in Eq.~\ref{eq:joint-stage-score}.
Let $A_h$ be the initial anchoring criterion and $A_t$ the later
task-specific appearance criterion. Their complete task definitions
are given in Appendix~\ref{app:task-operators}.
For noise, blur, haze, and low light, $A_h$ measures agreement with
the coarse anchor used to construct the initial proposal; SR and
colorization compare the measured LR or grayscale image directly.
The later criteria measure noise-tolerant residuals, coarse-band
agreement, LR or grayscale agreement, and scattering or re-exposure
residuals. These are distinct from the late objective $E_q$.

\paragraph{History-dependent appearance protection.}
Let $x_{\rm init}$ be the decoded reference at the first intervention
attempt. Fix
\begin{equation}
 s_h=\max(A_h(x_{\rm init};y),10^{-3}),\qquad
 s_t=\max(A_t(x_{\rm init};y),10^{-3}).
\end{equation}
Initially, $A_{q,k}(x;y)=A_h(x;y)/s_h$.
After an initial intervention has been accepted, let
$r_h=A_h(x_{\rm ref};y)/s_h$ at the current intervention step and maintain
$r_{\rm best}$, initialized to one, as the smallest normalized
anchoring score recorded at previous references or accepted endpoints,
including the current reference. Define
\begin{equation}
 w_h=\operatorname{clip}_{[0,1]}
       \frac{r_h-r_{\rm best}}{\max(1-r_{\rm best},10^{-6})},
 \qquad
 A_{q,k}(x;y)=(1-w_h)\frac{A_t(x;y)}{s_t}
                  +w_h\frac{A_h(x;y)}{s_h}.
\label{eq:rs-appearance-history}
\end{equation}
The weight is fixed during the current candidate comparison.
The outer scales in $J_{q,k}$ are independently fixed from the initial
reference as
$s_{\rm str}=\max(L_{\rm str}(x_{\rm init};y),10^{-3})$ and
$s_{\rm app}=\max(A_{q,k_{\rm init}}(x_{\rm init};y),10^{-3})$.
Thus, $s_h,s_t$ normalize the appearance criteria internally, whereas
$s_{\rm app}$ balances their combined score against structure.
The same history weight also protects the base image proposal as
specified in Eq.~\ref{eq:rs-base-appearance-proposal}.

\subsection{Construction of the structural descriptors}
\label{app:structure-construction}

This subsection specifies $C$, $M$, $g$, and $w_y$ in
Eq.~\ref{eq:rs-structure-descriptor}; the regional aggregation in
Eq.~\ref{eq:rs-region-energy} is unchanged.
Let $\mathcal B_s$ denote an $s\times s$ box average with reflection
padding, and let $Y(x)=0.299x_R+0.587x_G+0.114x_B$.
Structural analysis first box-smooths each image on its own pixel grid,
converts it to $[0,1]$ with clipping, and extracts luminance.
The smoothing size is 7 for denoising, deblurring, and dehazing, and
5 for low light, super-resolution, and colorization.
For low light, luminance is replaced by $\log(Y+0.02)$.
The resulting scalar image is bilinearly resized to a common analysis
canvas whose long side is at most 512 pixels, preserving the candidate's
aspect ratio with a minimum of 16 pixels per dimension.
For SR, the input luminance is resized from the LR grid to this same canvas.
Denote the resulting scalar field by $\ell_x$.

\paragraph{Locally normalized intensity and band responses.}
Define
\begin{equation}
\begin{aligned}
 f_x&=\mathcal B_5\ell_x,&
 c_x&=\mathcal B_{13}\ell_x,\\
 \mu_x&=\mathcal B_{17}c_x,&
 s_x&=\sqrt{\mathcal B_{17}[(c_x-\mu_x)^2]+10^{-4}},\\
 n_x&=\tanh((c_x-\mu_x)/s_x),&
 b_x&=\tanh((f_x-c_x)/s_x),\\
 C(x)&=(n_x,\tfrac12 b_x).
\end{aligned}
\label{eq:rs-descriptor-construction}
\end{equation}
Thus, $C$ has two channels. Both compare structure at fixed coordinates
after suppressing absolute brightness and local contrast differences.

\paragraph{Edges and input reliability.}
Use forward differences of $n_x$, with the final difference replicated
at the image boundary, to obtain $\nabla n_x$. Set
\begin{equation}
\begin{aligned}
 r_x&=\sqrt{\|\nabla n_x\|_2^2+10^{-6}},&
 g(x)&=\nabla n_x/r_x,\\
 M(x)&=\tanh\!\left(\frac{r_x}{\mathcal B_9r_x+0.02}\right),\\
 u_y&=\operatorname{clip}_{[0.05,2]}
       \left(\frac{M(y)}{\operatorname{median}_p M(y)_p+10^{-4}}\right),\\
 w_y&=0.5+0.5\operatorname{clip}_{[0,1]}
       \left(\frac{u_y}{\max(\langle u_y\rangle,10^{-6})}\right).
\end{aligned}
\label{eq:rs-edge-construction}
\end{equation}
The reliability weight depends only on the input. In the structural
discrepancy, $\rho_c(a)=\sqrt{a^2+10^{-6}}$.
The edge-support factor $(M(x)+M(y))/2$ is held fixed when differentiating
the directional term. The effective direction weight in
Eq.~\ref{eq:rs-structure-descriptor} is $\lambda_g=0.1$.
Regional means are formed by adaptive average pooling to $9\times16$;
the hard-region mean uses the largest 29 of these 144 values.

\subsection{Task-specific observation and appearance operators}
\label{app:task-operators}

The definitions below supply the task-dependent quantities used in the
main algorithm: $\mathcal P_q$ constructs an image proposal after alignment,
$A_h$ and $A_t$ supply the initial and later appearance criteria, and
$\mathcal D_q$ supplies the late forward-observation error $E_q$.
Their outputs enter the existing latent correction and acceptance rules;
they do not replace the restored image returned by the sampler.

\paragraph{Image conventions and common operators.}
In this subsection images are represented in $[0,1]$;
$[x]_{01}$ denotes componentwise clipping to this range.
The encoder and decoder interfaces convert to and from their native range.
Let $\bar Y(x)=(x_R+x_G+x_B)/3$ denote arithmetic grayscale, distinct
from the luminance $Y$ used for structure and exposure estimation.
For appearance scores, define
$\rho(a)=\sqrt{a^2+10^{-6}}-10^{-3}$ and average over all entries.
Let $D_f$ be area reduction to
$(\max(2,\lfloor H/f\rfloor),\max(2,\lfloor W/f\rfloor))$,
$U_f$ bilinear interpolation back to the original grid, and
$S_f=U_fD_f$. Bilinear and bicubic interpolation use
\texttt{align\_corners=False}.
For same-resolution tasks, the $A_q$ and $B_q$ in
Eq.~\ref{eq:rs-coarse-anchor} are $D_{f_q}$ and $U_{f_q}$.

\paragraph{Initial appearance anchoring.}
For noise, blur, haze, and low light, the initial proposal
$\mathcal P_q^h(x,y)$ is exactly the clipped construction in
Eq.~\ref{eq:rs-coarse-anchor}, with eight back-projection updates~\citep{irani1991improving}.
Its task choices are
\begin{equation}
\begin{array}{c|cccc}
q&\text{Noise}&\text{Blur}&\text{Haze}&\text{Low light}\\ \hline
f_q&4&8&2&4\\
b_q(y)&y&y&b_{\rm haze}(y)&b_{\rm low}(y).
\end{array}
\label{eq:rs-anchor-choices}
\end{equation}
The two nontrivial anchors are defined below. Their initial appearance
criterion compares coarse measurements, not the full proposal image:
\begin{equation}
 A_h(x;y)=\left\langle
 \rho\bigl(D_{f_q}x-D_{f_q}b_q(y)\bigr)
 \right\rangle.
\label{eq:rs-initial-appearance}
\end{equation}
SR and colorization use their directly measured quantities instead,
as specified in their task paragraphs.

\paragraph{Denoising.}
The late map is $\mathcal D_{\rm noise}(x)=x$; noise tolerance is supplied
by $u(y)$ in Eq.~\ref{eq:rs-observation}.
The middle appearance score instead uses an input-estimated statistical
noise radius. For each channel, estimate~\citep{donoho1994ideal}
\begin{equation}
 \widehat\sigma_c=
 \max\!\left(0.005,
 \frac{\operatorname{median}_p |(K*y_c)_p|}{0.6745}\right),
 \qquad K=\frac12\begin{pmatrix}1&-1\\-1&1\end{pmatrix},
\end{equation}
using valid convolution. Set
\begin{equation}
 v(x;y)=\sqrt{\max\!\left(
 \frac13\sum_c\mathcal B_{17}
       [(x_c-y_c)^2/\widehat\sigma_c^2],10^{-8}\right)},
 \qquad A_t(x;y)=\langle\rho([v(x;y)-1.25]_+)\rangle.
\label{eq:rs-noise-appearance}
\end{equation}
The middle proposal uses local regression to attenuate input-correlated
high-frequency components away from strong coarse edges. Define
\begin{equation}
\begin{aligned}
 h_x&=x-S_8x,&h_y&=y-S_8y,\\
 \beta(x,y)&=\operatorname{clip}_{[0,1]}
 \frac{\mathcal B_9[\sum_c h_{x,c}h_{y,c}]}
      {\max(\mathcal B_9[\sum_c h_{y,c}^2],10^{-8})},\\
 e_y&=\sqrt{\|\nabla S_8Y(y)\|_2^2+10^{-12}},&
 \omega_y&=\exp\!\left(-\frac{2e_y}{\max(\langle e_y\rangle,10^{-5})}\right),\\
 \mathcal P_{\rm noise}^{m}(x,y)
   &=\bigl[x-S_8(x-y)-\omega_y\beta(x,y)h_y\bigr]_{01}.
\end{aligned}
\label{eq:rs-noise-middle-proposal}
\end{equation}
Here the forward differences used for $e_y$ are zero-padded at the final
row and column. The local coefficient is recomputed from the current
aligned prediction; it is not a cached clean-image estimate.
This proposal does not replace the score in Eq.~\ref{eq:rs-noise-appearance}.

\paragraph{Deblurring.}
The late proxy is $\mathcal D_{\rm blur}(x)=K_b*x$, with a normalized
$11\times11$ Gaussian kernel of standard deviation 2 and reflection padding.
No blur kernel is estimated for the early/middle appearance criterion:
\begin{equation}
 A_t(x;y)=\langle\rho(S_8x-S_8y)\rangle.
\end{equation}
The later task proposal starts at
$p^{(0)}=[S_8y+(I-S_8)x]_{01}$ and applies four updates
$p^{(j+1)}=[p^{(j)}+S_8y-S_8p^{(j)}]_{01}$.
This specifies $\mathcal P_{\rm blur}^{t}$; the initial proposal uses
the eight-update construction above.

\paragraph{Super-resolution.}
The late map $\mathcal D_{\rm SR}$ is area reduction to the observed LR
size. For early/middle proposals and appearance scores, let $A_{\rm SR}$
be antialiased bicubic reduction to that size and $B_{\rm SR}$ bicubic
interpolation to the output size. The measurement is the LR image itself:
\begin{equation}
\begin{aligned}
 A_h(x;y)=A_t(x;y)&=\langle\rho(A_{\rm SR}x-y)\rangle,\\
 p^{(0)}&=[B_{\rm SR}y+(I-B_{\rm SR}A_{\rm SR})x]_{01},\\
 p^{(j+1)}&=[p^{(j)}+B_{\rm SR}(y-A_{\rm SR}p^{(j)})]_{01}.
\end{aligned}
\label{eq:rs-sr-task-operators}
\end{equation}
Both initial and later task proposals use eight updates. No full-resolution
anchor $b_q(y)$ is needed. Bicubic interpolation is used without
antialiasing for the upward map. These proposal operators and the late
area-reduction proxy have different roles; neither is asserted to reproduce
the full RealSR camera pipeline.

\paragraph{Colorization.}~\citep{levin2004colorization}
The late map is
$\mathcal D_{\rm color}(x)=\bar Y(x)\mathbf 1_3$, where
$\mathbf 1_3$ replicates the scalar image across RGB channels. Set
\begin{equation}
\begin{aligned}
 A_h(x;y)=A_t(x;y)&=\langle\rho(\bar Y(x)-\bar Y(y))\rangle,\\
 p^{(0)}&=x,\\
 p^{(j+1)}&=[p^{(j)}+
          (\bar Y(y)-\bar Y(p^{(j)}))\mathbf 1_3]_{01}.
\end{aligned}
\label{eq:rs-color-task-operators}
\end{equation}
The initial and later task proposals use eight and four updates,
respectively. Each unclipped update changes only the shared grayscale
component; clipping handles out-of-range channels. This task does not use
the spatial pyramid operators $A_q,B_q$ or an RGB restoration anchor.

\paragraph{Dehazing: input-derived anchor and late model.}
Let $\operatorname{dark}_{15}(u)_p$ be the minimum over RGB channels
and the $15\times15$ neighborhood of $p$, restricted to valid image pixels~\citep{he2011single}.
For the early anchor, take the pixels with the largest dark-channel values
(the top $\max(1,\lceil0.001HW\rceil)$), select the one with the largest
$Y$, and clip its RGB values from below at 0.10 to obtain airlight
$\mathbf a_h$. Compute
\begin{equation}
\begin{aligned}
 t_h^{\rm raw}&=[1-0.95\operatorname{dark}_{15}(y/\mathbf a_h)]_{01},\\
 t_h&=\operatorname{clip}_{[0.15,1]}
       \operatorname{GF}_{20,10^{-3}}(Y(y),t_h^{\rm raw}),\\
 b_{\rm haze}(y)&=[(y-\mathbf a_h)/t_h+\mathbf a_h]_{01}.
\end{aligned}
\label{eq:rs-haze-anchor}
\end{equation}
Here the guided filter is explicitly~\citep{he2013guided}
\begin{equation}
\begin{aligned}
 a&=\frac{\mathcal B_{41}(Ip)-\mathcal B_{41}I\,\mathcal B_{41}p}
          {\mathcal B_{41}(I^2)-(\mathcal B_{41}I)^2+10^{-3}},\\
 b&=\mathcal B_{41}p-a\mathcal B_{41}I,\qquad
 \operatorname{GF}_{20,10^{-3}}(I,p)=(\mathcal B_{41}a)I+\mathcal B_{41}b.
\end{aligned}
\end{equation}
The late model uses a separate, input-only transmission estimate.
Among the top $\max(1,\operatorname{round}(0.001HW))$ dark-channel pixels,
select the largest $\bar Y$ and clip its RGB values from below at 0.05
to obtain $\mathbf a_\ell$. Set
\begin{equation}
\begin{aligned}
 t_\ell&=\operatorname{clip}_{[0.20,1]}
 \mathcal B_{15}\!\left[1-0.95\operatorname{dark}_{15}
                  ([y/\mathbf a_\ell]_{01})\right],\\
 \widehat\eta_{\rm haze}(y)&=(t_\ell,\mathbf a_\ell),\qquad
 \mathcal D_{\rm haze}(x;\widehat\eta_{\rm haze})
   =[t_\ell x+(1-t_\ell)\mathbf a_\ell]_{01}.
\end{aligned}
\label{eq:rs-haze-late-map}
\end{equation}
Both estimates are fixed after construction. The early estimate supplies
an image anchor, whereas the late estimate only predicts the observation.

\paragraph{Dehazing: cached middle appearance model.}
Let $x_{\rm init}$ be the decoded reference at the first intervention
attempt, before its correction. Define $\mathcal S_{16}$ as area reduction
to an aspect-preserving grid of long side 16 (at least two pixels per
dimension), followed by bilinear interpolation back to the image grid.
The middle airlight $\mathbf a_m$ is the mean RGB of the top
$\max(1,\lceil0.001HW\rceil)$ pixels ranked by input luminance $Y(y)$.
Cache
\begin{equation}
 t_m=\mathcal S_{16}\!\left[
 \operatorname{clip}_{[0.05,1]}
 \frac{\sum_c(y_c-a_{m,c})(x_{{\rm init},c}-a_{m,c})}
      {\max(\sum_c(x_{{\rm init},c}-a_{m,c})^2,10^{-4})}
 \right].
\label{eq:rs-haze-middle-nuisance}
\end{equation}
With $F_m(x)=t_mx+(1-t_m)\mathbf a_m$, use
\begin{equation}
 A_t(x;y)=\langle\rho(F_m(x)-y)\rangle,\qquad
 p^{(j+1)}=\left[p^{(j)}+
 \frac{4t_m(y-F_m(p^{(j)}))}{1+4t_m^2}\right]_{01}.
\label{eq:rs-haze-middle-proposal}
\end{equation}
Starting at $p^{(0)}=x$, four updates give the later task proposal
$\mathcal P_{\rm haze}^{t}$. The cached $(t_m,\mathbf a_m)$ are not
re-estimated for trial candidates and are distinct from the late
input-only parameters.

\paragraph{Low light: input-derived anchor and late model.}
For the early anchor, approximate linear-light RGB by $y^{2.2}$ and set
\begin{equation}
\begin{aligned}
 \gamma_y&=\operatorname{clip}_{[1,8]}
   \frac{0.80}{\max(Q_{0.90}(Y(y^{2.2})),10^{-4})},\\
 b_{\rm low}(y)&=[\gamma_y y^{2.2}]_{01}^{1/2.2}.
\end{aligned}
\label{eq:rs-lowlight-anchor}
\end{equation}
$Q_{0.90}$ is the spatial 90th percentile. For the late model, estimate
illumination directly from the input:
\begin{equation}
 \widehat\eta_{\rm low}(y)=\ell_y
   =\operatorname{clip}_{[0.12,1]}\mathcal B_{31}(\max_c y_c),
 \qquad \mathcal D_{\rm low}(x;\ell_y)=[\ell_y x]_{01}.
\label{eq:rs-lowlight-late-map}
\end{equation}
This illumination field is fixed throughout late optimization.

\paragraph{Low light: cached middle appearance model.}
Using the same first reference $x_{\rm init}$ and $\mathcal S_{16}$ as
above, define
\begin{equation}
\begin{aligned}
 \ell_m&=\exp\!\left\{\mathcal S_{16}\!
  \left[\operatorname{clip}_{[-6,1]}
   (\log(Y(y)+0.01)-\log(Y(x_{\rm init})+0.01))\right]\right\},\\
 c_m&=\operatorname{clip}_{[0.5,2]}
      \operatorname{median}_p
       \frac{y}{\max(\ell_m x_{\rm init},0.01)},\qquad
 g_m=\operatorname{clip}_{[0.01,2]}(\ell_m c_m).
\end{aligned}
\label{eq:rs-lowlight-middle-nuisance}
\end{equation}
The median is computed separately per RGB channel. Cache $g_m$ and use
\begin{equation}
 A_t(x;y)=\langle\rho([g_mx]_{01}-y)\rangle,\qquad
 p^{(j+1)}=\left[p^{(j)}+
 \frac{4g_m(y-[g_mp^{(j)}]_{01})}{1+4g_m^2}\right]_{01}.
\label{eq:rs-lowlight-middle-reexposure}
\end{equation}
Four updates from $p^{(0)}=x$ define the re-exposure proposal
$\mathcal P_{\rm low}^{t}$. This cached model supplies the later
appearance score; the actual middle proposal additionally uses the
reflectance construction below.

\paragraph{History protection and the selected proposal.}
The preceding task paragraphs define the raw scores $A_h$ and $A_t$.
The existing history-dependent rule combines their normalized values into
$A_{q,k}$. In the selected configuration, the same weight $w_h$ also
forms the base later proposal
\begin{equation}
 \mathcal P_q^{\rm base}(x,y)
  =(1-w_h)\mathcal P_q^t(x,y)+w_h\mathcal P_q^h(x,y).
\label{eq:rs-base-appearance-proposal}
\end{equation}
Before an initial intervention has been accepted, the base proposal and
appearance criterion remain $\mathcal P_q^h$ and $A_h/s_h$.
RouteCal uses this initial proposal. In StructAlign, blur, haze, SR, and
colorization use $\mathcal P_q^{\rm base}$; noise uses
Eq.~\ref{eq:rs-noise-middle-proposal}. These proposal choices leave
the history-protected appearance score unchanged.

\paragraph{Low-light middle proposal: reflectance and positive gain.}
For an image $x$, decompose log-luminance as~\citep{land1971lightness,wei2018deepretinex}
\begin{equation}
\begin{aligned}
 l(x)&=\log(Y(x)+0.02),& i(x)&=S_{16}l(x),\\
 r(x)&=S_4(l(x)-i(x)),&
 R(x)&=r(x)-\langle r(x)\rangle,\\
 I(x)&=i(x)+\langle r(x)\rangle,&
 d(x)&=l(x)-i(x)-r(x).
\end{aligned}
\label{eq:rs-lowlight-reflectance}
\end{equation}
Here $S_{16}$ reduces each spatial dimension by a factor of 16; it is
different from the fixed-long-side smoother $\mathcal S_{16}$.
Starting at $u^{(0)}=x$, let $\mu=\langle Y(x)\rangle$ and apply four
reflectance updates:
\begin{equation}
\begin{aligned}
 L^{(j)}&=[\exp(I(u^{(j)})+R(y)+d(u^{(j)}))-0.02]_{01},\\
 \widetilde L^{(j)}&=
   [\mu L^{(j)}/\max(\langle L^{(j)}\rangle,10^{-4})]_{01},\\
 u^{(j+1)}&=\left[u^{(j)}
     \frac{\widetilde L^{(j)}}{\max(Y(u^{(j)}),10^{-3})}\right]_{01}.
\end{aligned}
\end{equation}
Normalize once more to obtain
$u=[\mu u^{(4)}/\max(\langle\max(Y(u^{(4)}),10^{-4})\rangle,10^{-4})]_{01}$.
This transfers the input's zero-mean coarse reflectance while retaining
the prediction's illumination and fine residual. Let
$p=\mathcal P_{\rm low}^{\rm base}(x,y)$. The positive gain is
\begin{equation}
\begin{aligned}
 a&=\operatorname{clip}_{[0,\log4]}
       S_8[\log(Y(p)+0.01)-\log(Y(u)+0.01)],\\
 \mathcal P_{\rm low}^{m}(x,y)
   &=\left[u\frac{[Y(u)\exp(a)]_{01}}{\max(Y(u),10^{-3})}\right]_{01}.
\end{aligned}
\label{eq:rs-lowlight-middle-proposal}
\end{equation}
The gain is recomputed for the current proposal and does not update the
cached $g_m$ used to score candidates.

\paragraph{Parameter sources.}
The noise radii, early haze/exposure anchors, and all late nuisance
parameters are estimated from $y$ alone. Only the middle haze transmission
and low-light gain use the first reference endpoint $x_{\rm init}$ in
addition to $y$; they are then cached. The denoising regression and
low-light positive-gain proposal depend on the current aligned image.
Blur, SR, and colorization have fixed late forward maps, so
$\widehat\eta_q$ is empty for those maps (as it is for the identity
denoising map). None of these estimates uses a ground-truth reference.

\subsection{RouteCal proposals and latent refinement}
\label{app:route-details}

\paragraph{Shared structural optimization.}
The sampling map composes a similarity transform with the exponential of a
coarse stationary velocity field. Translation is bounded to 32 pixels in
each direction, rotation to $3^\circ$, and log-scale to $0.04$.
The local field has grid long side 12 and displacement scale 8 pixels,
and is integrated by five scaling-and-squaring steps. The map specifies
where each output pixel samples the input image; it is not a forward
pixel-displacement operation.
We use 16 Adam steps with learning rate $0.08$.
The regularizer combines squared normalized global parameters, squared
normalized field magnitude, and a squared first-difference smoothness
statistic. Its weight is $0.02$.
The initial and 16 updated parameter states are screened at amplitudes
$\{0.125,0.25,0.5,0.75,1\}$. Among candidates passing discrete deformation
checks and attaining at least 80\% of the best structural gain, a smaller
deformation is retained. Discrete Jacobian checks are safeguards, not a
proof of globally invertible image resampling.

\paragraph{Coarse-content anchoring.}
For the pyramid proposal, let $A_q$ be area analysis downsampling and $B_q$
bilinear interpolation. The input-derived anchor is $b_q(y)$. Starting
from aligned image $x_k^w$, we compute
\begin{equation}
\begin{aligned}
x^{(0)}&=\operatorname{clip}_{[0,1]}
\left[B_qA_qb_q(y)+(I-B_qA_q)x_k^w\right],\\
x^{(j+1)}&=\operatorname{clip}_{[0,1]}
\left[x^{(j)}+B_q(A_qb_q(y)-A_qx^{(j)})\right].
\end{aligned}
\label{eq:rs-coarse-anchor}
\end{equation}
Clipping is applied at initialization and after each of the eight
back-projection updates. Appendix~\ref{app:task-operators} specifies
the task-dependent $A_q$, $B_q$, and $b_q(y)$, together with the
separate SR and colorization proposals. At initialization, the
anchor supplies the coarse measurements $A_qb_q(y)$, while the
aligned prediction supplies $(I-B_qA_q)x_k^w$.
$B_qA_q$ is not generally an idempotent projector, so this is a coarse/fine
construction, not an exact range/null-space decomposition. Clipping can
also change the fine-scale component.

\paragraph{Latent candidate selection and refinement.}
We test fractions $\{0.25,0.5,0.75,1\}$ of the encoding difference
in Eq.~\ref{eq:rs-routecal-delta}, bounding each candidate to
RMS 0.5. Each candidate is added to the reference clean latent
and decoded for evaluation with $J_{q,k}$. The candidate with
the lowest joint score is denoted by $d_0$.

Starting from a zero residual, we perform three Adam iterations
with learning rate 0.02 to optimize an additional correction:
\begin{equation}
\begin{split}
\min_r\;&J_{q,k}(\mathcal G(h_k^-+d_0+r);y)
+0.05\langle r^2\rangle\\
&+0.05\left\langle
|\mathcal G(h_k^-+d_0+r)
-\mathcal G(h_k^-+d_0)|
\right\rangle.
\end{split}
\label{eq:early-residual}
\end{equation}
After each iteration, the residual is spatially smoothed and bounded
to RMS 0.04; the total correction remains within RMS 0.5.
We evaluate each resulting candidate with $J_{q,k}$ and retain
the lowest-scoring correction across the initial candidates and
all refinement iterates as $d_k$. Thus, refinement does not
automatically replace a better initial candidate.
Only the residual is optimized; the editor and VAE parameters
remain frozen.

\paragraph{Early write cap.}
With $n_k$ the RMS native scheduler displacement and $N_k$ the previous
intervention count, the maximum coefficient is
\begin{equation}
c_{\max}=\min\left\{4(1-\sigma_k)(0.75)^{N_k},
\frac{2n_k}{\max(\|d_k\|_{\mathrm{rms}},\varepsilon)}\right\}.
\end{equation}
The implementation screens fractions $\{1,0.75,0.5,0.25\}c_{\max}$ and
$\min(1-\sigma_k,c_{\max})$. Let $v_k^-$ be the cached velocity from the preceding scheduler update,
and let $\sigma_k$ denote the noise level of the state actually being
modified. The reference is $h_k^-=z_k-\sigma_kv_k^-$.
For $\sigma_k<1$, the implementation screens
$\mathcal G(h_k^-+[c/(1-\sigma_k)]d_k)$ and writes $z_k+cd_k$.
This decoded endpoint preview is not a fresh same-time model prediction,
nor is it simply $\mathcal G(z_k+cd_k-\sigma_kv_k^-)$.
A minimum absolute decrease of $\epsilon_R=0.002$ in the normalized
joint score is required. The cap bounds the
live displacement but does not imply $c\le1-\sigma_k$.

\subsection{StructAlign safeguards}
\label{app:struct-details}

\paragraph{Middle proposals and primary selection.}
After alignment, StructAlign applies the task proposal in
Appendix~\ref{app:task-operators} without changing $A_{q,k}$.
Both $x_k^p$ and the decoded proposal $x_k^d=\mathcal G(h_k^-+d_k)$
must reduce $J_{q,k}$ by at least $0.002$ relative to $x_k^{\rm ref}$.
Structural trials at $\alpha\in\{0.5,1\}$ require the same minimum
decrease relative to the fresh prediction $\hat x_{0,k}$. Among primary trials retaining at least 80\% of the
best joint-score reduction, selection minimizes new high-frequency
flat-region chroma. The statistic ranks full candidate actions and does
not filter the retained image.

\paragraph{Primary target following.}
For the primary action only, the same callback can test an additional
correction $\mathcal E(x_k^d)-\mathcal E(\widetilde x_{0,k})$ capped at RMS 0.08.
It must reduce the RGB RMS distance to $x_k^d$ by at least $10^{-5}$
without increasing the joint score and pass the directional and
orthogonal response checks below.

\paragraph{Second-alignment gate and selection.}
Let $\Omega$ be the analysis grid, $\Omega_e$ the upper-quartile reliable
joint-gradient support, and $\chi(p)$ the cosine of the task-filtered,
locally standardized luminance gradients. The gate is
\begin{equation}
G_k=\frac1{|\Omega|}\sum_{p\in\Omega_e}
\mathbf1[\chi(p)\le 0.90],\qquad G_k\ge 0.010.
\label{eq:rs-second-gate}
\end{equation}
The gate compares $x_k^{\rm ref}$ with $y$ on $\Omega_e$ and normalizes by $|\Omega|$.
Relative to $\hat x_{0,k}$, the RGB RMS distance to $x_k^d$ must
fall by at least 5\%, and signed edge agreement with $x_k^d$ must
improve by 0.01 or reach 0.90.
Directional cosine must be at least 0.2, with orthogonal-response fraction
at most 0.95. Qwen selects the smallest passing strength.
FLUX.2 first selects a strength by the primary rule and checks only
that strength against these additional criteria.

\paragraph{Subsequent latent-error cancellation.}
Let $a_j$ include the accepted endpoint action and any accepted immediate
target-following residual. The requested endpoint and stored discrepancy are
\begin{equation}
 \hat z_{0,j}^{\mathrm{target}}=F_j(z_j)+a_j,
 \qquad e_j=\hat z_{0,j}^{\mathrm{real}}-\hat z_{0,j}^{\mathrm{target}}.
 \label{eq:rs-realization-error}
\end{equation}
Using the fresh endpoint map \(F_k\) from
Eq.~\ref{eq:endpoint}, define
\(T_k(z,a)=z+(1-\sigma_k)a\) as a compact notation local to this
cancellation test. The bounded request and measured response are
\begin{equation}
d_c=-e_j\min\left(1,\frac{0.08}{\max(\|e_j\|_{\mathrm{rms}},10^{-12})}\right),
\qquad r_c=F_k(T_k(z_k,d_c))-F_k(z_k).
\end{equation}
The response must satisfy
\begin{equation}
\begin{aligned}
\|d_c\|_{\mathrm{rms}}-\|r_c-d_c\|_{\mathrm{rms}}&\ge10^{-5},\\
\cos(r_c,d_c)&\ge 0.2,\\
\frac{\|r_c-\operatorname{proj}_{d_c}r_c\|_{\mathrm{rms}}}
{\max(\|r_c\|_{\mathrm{rms}},\varepsilon)}&\le 0.95.
\end{aligned}
\label{eq:rs-corrector-test}
\end{equation}
No observation score enters this test. A valid stored structural transaction
is required; the request is applied relative to the current endpoint.

\subsection{ObsRefine screening}
\label{app:late-details}

Let $Y$ be luminance, $B_s$ a box filter, and $\operatorname{tRMS}$ the RMS
after discarding the lowest and highest 10\% of absolute responses.
On the detail-analysis canvas, define
\begin{equation}
\begin{aligned}
\nu(x)&=\frac{Y(x)-B_{15}Y(x)}
{\sqrt{B_{15}[(Y(x)-B_{15}Y(x))^2]+10^{-4}}},\\
H(x)&=0.65\operatorname{tRMS}(B_3\nu(x)-B_7\nu(x))
+0.35\operatorname{tRMS}(B_7\nu(x)-B_{15}\nu(x)).
\end{aligned}
\label{eq:rs-detail}
\end{equation}
For a decoded proposal or actual same-time candidate $x'$, require
\begin{equation}
\begin{aligned}
E_q(x';y)&\le 0.99E_q(\hat x_{0,k};y),\\
L_{\mathrm{stru}}(x';y)&\le L_{\mathrm{stru}}(\hat x_{0,k};y)
+0.002+0.01|L_{\mathrm{stru}}(\hat x_{0,k};y)|,\\
H(x')&\ge 0.95H(\hat x_{0,k}).
\end{aligned}
\label{eq:rs-late-proposal-test}
\end{equation}
These are local, score-based conditions, not guarantees about ground truth
or the final output. The image preservation regularizer in
Eq.~\ref{eq:rs-late-objective} uses native decoder values in $[-1,1]$;
the observation term separately converts to $[0,1]$.

Adam iterates must improve observation error by at least 1\% to remain
eligible. If any reach the 50\% reduction target, selection is restricted
to those iterates. Among iterates within 1\% of the best remaining error,
the smallest RMS residual is retained. This iterate selection precedes
the strength screening and same-time tests; it is not an additional
requirement that every accepted live action achieve a 50\% reduction.

\subsection{Execution order and accounting}
\label{app:execution}

All sampling-step indices are one-based. An intervention at step $k$
acts on the state after the $k$th scheduler update and uses the noise
level associated with that state. Ordinary sampling resumes after the
checks and any accepted update at that intervention step.

\paragraph{Qwen-Image-Edit (40 steps).}
The execution order is
\begin{enumerate}[leftmargin=*,nosep]
 \item At step 5, construct the early alignment/appearance proposal,
 screen latent corrections and cached-velocity previews, and apply a
 passing bounded early write.
 \item Starting at step 15, attempt the primary structural transaction.
 If it fails, retry within the window ending at step 22.
 \item One step after a successful primary update, evaluate the
 second-alignment gate. If it triggers, test a second update.
 If accepted, test its latent-error correction one step later.
 Otherwise, the controller may correct the primary error at the
 second opportunity.
 \item At steps $\{25,27,29,31,33,35,37,39\}$, independently compute the
 current endpoint, optimize a late residual, screen strengths, and
 verify eligible realized responses.
\end{enumerate}
\paragraph{FLUX.2 (50 steps).}
FLUX.2 uses the same proposals, with second-alignment selection
as specified in Appendix~\ref{app:struct-details}.
\begin{enumerate}[leftmargin=*,nosep]
 \item At step 10, construct and screen the early alignment/appearance
 proposal and apply a passing bounded RouteCal update.
 \item At step 19, attempt the primary structural transaction.
 Unlike Qwen's adaptive retry window, the FLUX.2 configuration uses
 fixed middle-stage opportunities at steps 19, 20, and 21.
 \item At step 20, evaluate the second-alignment gate regardless of
 the outcome at step 19. If the gate triggers, test a structural
 update. If no structural update is selected, the controller may
 instead attempt to correct a stored latent error from step 19.
 At step 21, only a stored latent error from step 20 is eligible
 for correction.
 \item At steps $\{35,37,39,41,43,45,47,49\}$, independently compute
 the current endpoint, optimize a late residual, screen strengths,
 and verify eligible realized responses.
\end{enumerate}

\paragraph{Shared late-stage settings and query accounting.}
For both backbones, the multipliers
$(m_1,\ldots,m_8)=(1,0.75,0.5,0.375,0.25,0.1875,0.125,0.0625)$
correspond one-to-one to the eight late interventions in chronological
order. At the $i$th late intervention, the tested endpoint strengths are
$\alpha\in\{0.25m_i,m_i\}$. Adam uses learning rate $0.03$ and RMS bound
$0.30$, with four to eight iterations. After at least four iterations,
it can stop upon a 50\% observation improvement or two consecutive
relative gains below $0.5\%$. A reference error at or below $10^{-10}$
skips refinement. The realization search needs at most two candidate
velocity queries, in addition to its reference query; these are not
necessarily individual network forward passes when guidance is used.

\section{Derivations and scope of local guarantees}
\label{app:control-properties}

The following statements explain the update and verification rules.
They do not establish an optimal partition into three stages or a
ground-truth restoration guarantee.

\paragraph{Fixed-noise transport.}
Suppose a state is represented as
$z_\sigma=(1-\sigma)z_0+\sigma\epsilon$.
Replacing $z_0$ by $z_0+a$ and holding $\epsilon$ fixed gives
\begin{equation}
 z_\sigma'=(1-\sigma)(z_0+a)+\sigma\epsilon
           =z_\sigma+(1-\sigma)a.
\end{equation}
This is the transport in Eq.~\ref{eq:rs-transport}.
It is an algebraic construction under the chosen interpolation,
not a claim that the frozen vector field preserves the chosen
decomposition after intervention.

\paragraph{Requested versus realized endpoint.}
At fixed time and condition, abbreviate the vector field by $v(z)$ and
write $F(z)=z-\sigma v(z)$. With $z'=z+(1-\sigma)a$, the realized response is
\begin{equation}
 F(z')-F(z)=(1-\sigma)a-\sigma\bigl(v(z')-v(z)\bigr).
\end{equation}
Consequently, its discrepancy from the requested endpoint is exactly
\begin{equation}
 F(z')-\bigl(F(z)+a\bigr)
 =-\sigma\bigl[a+v(z')-v(z)\bigr].
 \label{eq:transport-discrepancy}
\end{equation}
This follows by substitution and collecting terms. For $\sigma>0$,
exact endpoint realization would require $v(z')-v(z)=-a$, which is not
enforced by the frozen editor. The identity therefore motivates
same-time evaluation; it does not imply that residual cancellation
must succeed. It applies to middle/late fresh-velocity evaluation,
not to RouteCal's decoded preview rule.

\paragraph{Intervention-local late non-increase.}
Let $x_{\mathrm{ref}}=\mathcal G(F_k(z_k))$ and let $x_{\mathrm{out}}$
be the same-time endpoint after the late decision. Assume the reference
and candidates are evaluated with the same fixed observation model,
uncertainty floor, and score definitions. If all candidates fail,
$x_{\mathrm{out}}=x_{\mathrm{ref}}$. Otherwise, the retained candidate
passes the three tests in Eq.~\ref{eq:rs-late-proposal-test}.
To match the numerical acceptance criteria in that equation, define
\begin{equation}
  \gamma_E=0.01,\qquad
  \epsilon_{L,k}
  =0.002+0.01\left|L_{\mathrm{stru}}(x_{\mathrm{ref}};y)\right|,
  \qquad
  \gamma_H=0.95.
  \label{eq:rs-late-thresholds}
\end{equation}
In either case,
\begin{equation}
 \begin{aligned}
 E_q(x_{\mathrm{out}};y)&\le E_q(x_{\mathrm{ref}};y),\\
 L_{\mathrm{stru}}(x_{\mathrm{out}};y)&\le
 L_{\mathrm{stru}}(x_{\mathrm{ref}};y)+\epsilon_{L,k},\\
 H(x_{\mathrm{out}})&\ge \gamma_H H(x_{\mathrm{ref}}).
 \end{aligned}
 \label{eq:intervention-property}
\end{equation}
For a retained nonzero action with positive reference error, the first
inequality strengthens to
\begin{equation}
E_q(x_{\mathrm{out}};y)
\le(1-\gamma_E)E_q(x_{\mathrm{ref}};y).
\end{equation}
The proof is the two-case argument above: rejection is identity, and
acceptance explicitly enforces the inequalities. This is a property
of the acceptance rule, not convergence of the Adam subproblem.

The inequalities apply only at the evaluated intervention step.
Subsequent scheduler steps can change all three scores. A mismatched
forward model can favor a restoration that is less faithful to the
unknown clean image, and preserved mid-band energy does not imply
preserved semantic detail. Thus, neither monotone error across the
whole trajectory nor improved PSNR/LPIPS follows from
Eq.~\ref{eq:intervention-property}.

\paragraph{Scope of minimum control and stage decomposition.}
The late rule prefers the smallest proposal-feasible strength on a
finite tested direction, with a distinct observation-best fallback.
It is not a minimization over all latent directions, all strengths,
or all realized-feasible candidates. Likewise, the three-stage design
is motivated by phase-dependent evidence and editability and tested
empirically; these derivations do not prove that all three stages help
every task. This distinction is particularly important when an
ablation improves a task-specific metric.

\section{Experimental details}
\label{app:exp-details}

\subsection{Dataset sources and benchmark construction}
\label{app:exp-data}

Table~\ref{tab:exp-data} specifies the evaluation sources and the pairing
used for each task. The benchmark uses fixed subsets, not the full test
sets of these datasets. Source pairs follow the fixed benchmark
manifest. Haze is
balanced between indoor and outdoor images, and REED fixes the input
exposure to N3 before selecting scene pairs. FlowSteer100 uses uniform
sampling without replacement from its 100 source images.

\begin{table}[h]
\centering
\small
\setlength{\tabcolsep}{4pt}
\caption{Evaluation data. Each task contains 50 pairs. Noise and haze
are synthetic degradations; GoPro blur is constructed by frame averaging.
REED and RealSR provide paired captures.}
\label{tab:exp-data}
\begin{tabular}{@{}p{.17\linewidth}p{.26\linewidth}p{.49\linewidth}@{}}
\toprule
Task & Source & Input-reference pairing \\
\midrule
Denoising & CBSD68 & Released \texttt{noisy25} image and same-name \texttt{original\_png} image. \\
Dehazing & RESIDE SOTS & 25 indoor and 25 outdoor hazy/clean pairs. \\
Low light & REED test & Same scene, N3 ($-3$EV) input and N0 reference. \\
Super-resolution & RealSR V3 test & Canon/Nikon $\times4$ LR/HR pairs from the released test directories. \\
Deblurring & GoPro test & Same sequence and frame name in the blur/sharp directories. \\
Colorization & FlowSteer100 & Arithmetic RGB mean, rounded down to 8-bit values and replicated across channels; original RGB reference. \\
\bottomrule
\end{tabular}
\end{table}

\paragraph{Public sources.}
CBSD68 derives from the Berkeley segmentation benchmark~\citep{martin2001database};
the paired clean/noisy files used here are distributed in the
\href{https://github.com/clausmichele/CBSD68-dataset}{CBSD68 dataset archive}.
The other sources are the
\href{https://sites.google.com/view/reside-dehaze-datasets/reside-standard}{RESIDE SOTS release},
\href{https://github.com/juvenoia/REED}{REED release},
\href{https://github.com/csjcai/RealSR}{RealSR V3 release},
\href{https://seungjunnah.github.io/Datasets/gopro}{GoPro test release}, and
\href{https://huggingface.co/datasets/lwickrem/FlowSteer100}{FlowSteer100 archive}.
The manifests record source keys, sample IDs, crop boxes,
image sizes, and checksums for each pair.

\paragraph{Cropping and resolution.}
The fixed manifest specifies crop coordinates, with a maximum
reference area of $1{,}048{,}576$ pixels and a spatial alignment of 16 pixels.
Input and reference use the same crop coordinates for equal-resolution
tasks. For RealSR, reference coordinates are four times the low-resolution
coordinates, preserving the released scale relationship. No resampling
is applied when constructing these crops, and the derived pairs are saved
as PNG files. The selected FlowSteer100 images remain at their native
resolution without cropping. These procedures are separate from any
internal resizing or canvas handling performed by an editor.

\paragraph{Metrics.}
PSNR and SSIM are computed on RGB arrays in $[0,1]$ using a data range
of one. SSIM uses the channel-aware implementation in scikit-image.
LPIPS uses AlexNet with images mapped to $[-1,1]$. Each metric is
computed per image and then averaged over the 50-image task subset.
No additional evaluation border crop or luminance-only conversion is
applied. RealSR follows this same RGB evaluation protocol.
References are used only for evaluation.

\paragraph{Restoration instructions.}
Table~\ref{tab:exp-prompts} lists the exact task-specific restoration
instructions supplied with the degraded input. The same instruction
is used for all 50 images of a task, for both Qwen-Image-Edit and
FLUX.2, and across all compared methods.

\begin{table}[ht]
\centering
\small
\setlength{\tabcolsep}{4pt}
\renewcommand{\arraystretch}{1.12}
\caption{Exact restoration instructions used for the six tasks.}
\label{tab:exp-prompts}
\begin{tabular}{@{}p{.18\linewidth}p{.77\linewidth}@{}}
\toprule
Task & Restoration instruction \\
\midrule
Denoising & Remove image noise and restore clean, natural details while preserving the original content, geometry, identity, colors, and text. \\
Dehazing & Remove haze and restore clear visibility and natural contrast while preserving the original content, geometry, identity, colors, and text. \\
Low light & Correct low-light degradation and restore natural brightness and contrast while preserving the original content, geometry, identity, colors, and text. \\
Super-resolution & Upscale the image by 4x and restore natural high-resolution details while preserving the original content, geometry, identity, colors, and text. \\
Deblurring & Remove motion blur and restore a sharp, natural image while preserving the original content, geometry, identity, colors, and text. \\
Colorization & Colorize this grayscale image with natural, realistic, and semantically plausible colors while preserving the original content, geometry, identity, lighting, text, and fine details. \\
\bottomrule
\end{tabular}
\end{table}

\subsection{Baseline reproduction and adaptation}
\label{app:exp-baselines}

Our reproduction principle is to preserve the published update sequence
and official settings where applicable, while making the modifications
required by a common input benchmark and conditional latent backbones
explicit. The reference implementations are
\href{https://github.com/annegnx/PnP-Flow}{PnP-Flow} and
\href{https://github.com/StanleyChanGroup/FlowSteer-CVPRF2026}{FlowSteer}.
Neither baseline uses RestoreSteer's three-stage controller or its
accept/reject checks.

\paragraph{PnP-Flow.}
Our implementation follows the update sequence of the original PnP-Flow
solver~\citep{pnpflow2024}: a data-fidelity gradient step, reprojection onto
the flow path by interpolation with fresh noise, time-dependent flow
denoising, and averaging over noise samples. Following the official test
script, we use 100 iterations, five noise samples per iteration, a base
learning rate of 1.0, and the $(1-t)^\alpha$ learning-rate schedule.
The schedule exponent $\alpha$ is set to 0.8 for denoising, 0.01 for
deblurring, and 0.3 for super-resolution. Because the original implementation
does not provide settings for dehazing, low-light restoration, or
colorization, we use $\alpha=1.0$ for these task extensions.

The original solver operates on image-space flow priors. Here its state
is a clean latent of the chosen editor, and the data gradient is computed
through the frozen VAE decoder. The flow prior is conditioned on the
benchmark observation and task instruction. The adjoint-based image
initialization is encoded into the latent space; haze and low-light
extensions use identity-adjoint initialization. This implements the
published update sequence with the chosen conditional latent prior.

All methods use the same benchmark observations. The forward maps
are identity for noise, Gaussian convolution for blur, area reduction
for SR, arithmetic grayscale for colorization, and estimated scattering
or illumination for haze and low light. Gaussian blur and area reduction
are approximations for GoPro motion blur and RealSR camera degradation.

\paragraph{FlowSteer.}
The adaptation retains the published operator-aware correction along
the flow trajectory and the task-dependent correction schedule.
The Qwen denoising run uses the official-schedule identity configuration;
deblurring uses the official-schedule Gaussian/Wiener configuration.
SR and colorization use task-specific observation operators.
The original FLUX.1-dev text-to-image implementation uses inversion
and cached attention to introduce the input image. Here, each editor's
native image-conditioning interface supplies the same observation and
restoration instruction, replacing that conditioning route while retaining
the decode-correct-encode observation update.
FLUX.2 uses a
50-step adaptation with the correction schedule expressed relative to
the sampling length. Haze and low-light restoration extend the original
task set using atmospheric and illumination operators. We adapt the
time convention, latent interface, and task conditioning to Qwen and
FLUX.2 while retaining FlowSteer's operator-based correction procedure.

\paragraph{Comparison budget.}
The native editors, FlowSteer, and RestoreSteer use 40 Qwen or 50 FLUX.2
scheduler steps, whereas PnP-Flow has its own iteration and resampling
budget. RestoreSteer also adds VAE optimization and same-time velocity
queries. The comparison uses each method's stated inference schedule,
with computational costs determined by its optimization and resampling
operations.

\begingroup
\paragraph{Validation with known forward operators.}
To assess the complete adaptations when input construction and correction
operators match, we construct separate SR and deblurring inputs from the
benchmark's 50 clean references per task. SR uses $\times4$ non-overlapping
area downsampling; deblurring uses an $11\times11$ Gaussian kernel with
standard deviation 2 and circular boundaries. Both baselines receive the
same synthesized observation, instruction, output geometry, and matching
operator. References are used only for offline construction and evaluation.

Table~\ref{tab:baseline-validation} reproduces the main benchmark's key
trends: PnP-Flow improves SR PSNR/SSIM on both backbones, while FlowSteer
improves Qwen SR and deblurring PSNR/SSIM but remains below Native on
FLUX.2. Thus, these backbone-dependent patterns also occur with known
operators; the comparison concerns performance trends, not absolute scores
between synthesized and real observations.

\begin{table}[htbp]
\centering

\small
\setlength{\tabcolsep}{4pt}
\caption{Baseline validation with matched forward operators, 50 images
per task. Bold marks the best value per backbone and task.}
\label{tab:baseline-validation}
\begin{tabular}{@{}ll*{6}{r}@{}}
\toprule
Backbone & Method & \multicolumn{3}{c}{SR} & \multicolumn{3}{c}{Deblurring} \\
\cmidrule(lr){3-5}\cmidrule(lr){6-8}
& & PSNR$\uparrow$ & SSIM$\uparrow$ & LPIPS$\downarrow$
& PSNR$\uparrow$ & SSIM$\uparrow$ & LPIPS$\downarrow$ \\
\midrule
Qwen & Native & 19.10 & 0.522 & 0.263 & 17.16 & 0.437 & 0.306 \\
Qwen & PnP-Flow & \textbf{29.13} & \textbf{0.822} & \textbf{0.185} & 13.74 & 0.388 & 0.746 \\
Qwen & FlowSteer & 20.31 & 0.665 & 0.428 & \textbf{23.40} & \textbf{0.869} & \textbf{0.226} \\
FLUX.2 & Native & 15.32 & 0.407 & \textbf{0.368} & \textbf{20.01} & \textbf{0.633} & \textbf{0.323} \\
FLUX.2 & PnP-Flow & \textbf{21.24} & \textbf{0.532} & 0.441 & 19.02 & 0.586 & 0.605 \\
FLUX.2 & FlowSteer & 12.27 & 0.113 & 1.121 & 16.77 & 0.316 & 0.888 \\
\bottomrule
\end{tabular}
\end{table}

\endgroup

\subsection{FlowSteer intervention noise levels}
\label{app:flowsteer-noise}
\begingroup

FlowSteer improves PSNR and SSIM over Native on all six Qwen tasks,
whereas its FLUX.2 results are less consistent. To explain this difference more clearly, Table~\ref{tab:flowsteer-noise} compares native scheduler
coefficients at the same reference intervention ratios. The SR and
deblurring windows follow Table~2 of
\citet{wickremasinghe2025flowsteer}; dehazing and low light use the task
extensions described in Appendix~\ref{app:exp-baselines}. Triplets denote
intervention start, strength change, and end. Steps are one-based, with
actual progress $\tau=(s-1)/(N-1)$, and each $\sigma$ is averaged over
the task's 50 images.

\begin{table}[htbp]
\centering

\footnotesize
\setlength{\tabcolsep}{3pt}
\caption{FlowSteer reference ratios, executed steps, and native scheduler
noise coefficients on Qwen ($N=40$) and FLUX.2 ($N=50$).}
\label{tab:flowsteer-noise}
\resizebox{\linewidth}{!}{%
\begin{tabular}{@{}llllll@{}}
\toprule
Task & Ratios (\%) & Qwen steps & Qwen mean $\sigma$
& FLUX.2 steps & FLUX.2 mean $\sigma$ \\
\midrule
Denoising & 50 / 75 / 95 & 21 / 30 / 38 & 0.594 / 0.344 / 0.061 & 25 / 38 / 48 & 0.840 / 0.624 / 0.179 \\
Haze & 50 / 70 / 85 & 21 / 28 / 34 & 0.599 / 0.410 / 0.214 & 25 / 35 / 43 & 0.845 / 0.701 / 0.471 \\
Low light & 50 / 70 / 85 & 21 / 28 / 34 & 0.633 / 0.445 / 0.238 & 25 / 35 / 43 & 0.883 / 0.764 / 0.551 \\
SR & 50 / 70 / 85 & 21 / 28 / 34 & 0.631 / 0.443 / 0.237 & 25 / 35 / 43 & 0.880 / 0.759 / 0.545 \\
Blur & 70 / 80 / 90 & 28 / 32 / 36 & 0.440 / 0.308 / 0.154 & 35 / 40 / 45 & 0.755 / 0.642 / 0.444 \\
Colorization & 40 / 50 / 95 & 17 / 21 / 38 & 0.692 / 0.599 / 0.062 & 21 / 25 / 48 & 0.883 / 0.846 / 0.186 \\
\bottomrule
\end{tabular}%
}
\end{table}

The same ratios correspond to higher native scheduler $\sigma$ on
FLUX.2 across all six tasks. FlowSteer corrects an image decoded from the
current noisy latent, while RestoreSteer evaluates and corrects the
predicted clean endpoint. For SR, for example, FlowSteer's measurement
update compares a downsampled, still-noisy prediction with the observed LR
image. The correction can therefore respond to intermediate noise as well
as restoration error, introducing artifacts into subsequent generation.
This provides a contributing explanation for the cross-backbone results,
consistent with FlowSteer's noise-sensitivity analysis and discussion of
empirical schedules~\citep[Sections~4.1-4.2 and~11.1]{wickremasinghe2025flowsteer}.

We additionally evaluate Qwen-reference $\sigma$ windows on all six
FLUX.2 tasks. Qwen's three intervention coefficients are mapped to the
closest positions on the native FLUX.2 sampling grid. The mapping uses
scheduler coefficients and output dimensions, not reference images or
restoration scores. Only intervention positions change; observations,
instructions, output sizes, the frozen model, native scheduler, observation
operators, correction rules, strengths, and random seeds remain fixed.

\begin{table}[htbp]
\centering

\small
\setlength{\tabcolsep}{4pt}
\caption{FlowSteer with original and Qwen-reference $\sigma$ windows,
compared with RestoreSteer on FLUX.2. Means over 50 images per task.
Bold marks the best value within each task.}
\label{tab:flowsteer-noise-tuning}
\resizebox{\linewidth}{!}{%
\begin{tabular}{@{}lllrrr@{}}
\toprule
Task & Method / configuration & Steps: start / change / end
& PSNR$\uparrow$ & SSIM$\uparrow$ & LPIPS$\downarrow$ \\
\midrule
Denoising & FlowSteer: original ratios & 25 / 38 / 48 & 20.83 & 0.503 & 0.420 \\
Denoising & FlowSteer: Qwen-reference $\sigma$ & 39 / 45 / 49 & 21.82 & 0.516 & 0.427 \\
Denoising & RestoreSteer & --- & \textbf{25.80} & \textbf{0.783} & \textbf{0.174} \\
Haze & FlowSteer: original ratios & 25 / 35 / 43 & 16.55 & 0.700 & 0.192 \\
Haze & FlowSteer: Qwen-reference $\sigma$ & 39--40 / 44--45 / 48 & 17.24 & 0.781 & 0.155 \\
Haze & RestoreSteer & --- & \textbf{19.80} & \textbf{0.803} & \textbf{0.135} \\
Low light & FlowSteer: original ratios & 25 / 35 / 43 & 14.62 & 0.653 & 0.304 \\
Low light & FlowSteer: Qwen-reference $\sigma$ & 41 / 45 / 48 & 15.29 & 0.702 & 0.283 \\
Low light & RestoreSteer & --- & \textbf{18.40} & \textbf{0.784} & \textbf{0.189} \\
SR & FlowSteer: original ratios & 25 / 35 / 43 & 12.15 & 0.105 & 1.142 \\
SR & FlowSteer: Qwen-reference $\sigma$ & 40--41 / 45 / 48 & 18.11 & 0.287 & 0.890 \\
SR & RestoreSteer & --- & \textbf{21.13} & \textbf{0.549} & \textbf{0.350} \\
Blur & FlowSteer: original ratios & 35 / 40 / 45 & 15.73 & 0.251 & 0.886 \\
Blur & FlowSteer: Qwen-reference $\sigma$ & 45 / 47 / 49 & 19.28 & 0.463 & 0.498 \\
Blur & RestoreSteer & --- & \textbf{21.10} & \textbf{0.576} & \textbf{0.312} \\
Colorization & FlowSteer: original ratios & 21 / 25 / 48 & 11.77 & 0.258 & 0.691 \\
Colorization & FlowSteer: Qwen-reference $\sigma$ & 35 / 39 / 49 & 18.62 & 0.517 & 0.533 \\
Colorization & RestoreSteer & --- & \textbf{24.61} & \textbf{0.887} & \textbf{0.164} \\
\bottomrule
\end{tabular}%
}
\end{table}

The adjusted
windows improve FlowSteer's mean PSNR and SSIM on all six tasks and reduce
LPIPS on five, supporting intervention-noise conditions as a factor in the
transfer. RestoreSteer retains higher mean PSNR and SSIM and lower LPIPS
than both FlowSteer configurations on all six tasks.
Table~\ref{tab:main} retains the original reference configuration;
Table~\ref{tab:flowsteer-noise-tuning} reports the additional schedule
adjustment alongside RestoreSteer for direct comparison.
\endgroup

\subsection{RestoreSteer settings}
\label{app:exp-settings}

\paragraph{Intervention schedules.}
On Qwen, RouteCal acts after step 5. StructAlign starts at step 15,
with primary retries through step 22; accepted structural actions
determine the subsequent alignment and response-correction opportunities.
ObsRefine acts at steps $\{25,27,29,31,33,35,37,39\}$.
On FLUX.2, the corresponding early step is 10, middle opportunities
are at steps 19--21, and the late intervention steps are
$\{35,\allowbreak37,\allowbreak39,\allowbreak41,\allowbreak43,
\allowbreak45,\allowbreak47,\allowbreak49\}$.
For both backbones, the ordered multipliers
\[
(m_1,\ldots,m_8)=(1,0.75,0.5,0.375,0.25,0.1875,0.125,0.0625)
\]
correspond one-to-one to the eight late interventions.
At the $i$th late intervention, we test endpoint strengths
$\alpha\in\{0.25m_i,m_i\}$.

\paragraph{Early and middle optimization.}
Structural alignment uses 16 Adam steps at learning rate 0.08,
deformation regularization weight 0.02, and retains a smaller tested
deformation achieving at least 80\% of the best structural gain.
Encoding differences are tested at fractions $\{0.25,0.5,0.75,1\}$
with total RMS at most 0.5. Decoder-based residual refinement uses
three Adam steps at learning rate 0.02, latent and image penalty
weights of 0.05, and residual RMS at most 0.04.
RouteCal previews and StructAlign structural trials require
a joint-score decrease of at least $0.002$ relative to their
respective references. Middle-stage
primary endpoint strengths are $\{0.5,1\}$. The second-alignment gate
uses a gradient-direction cosine threshold of 0.90 and a support
fraction threshold of 0.010. Response checks require directional
cosine at least 0.2 and orthogonal-response fraction at most 0.95.
The internal latent-error correction is bounded to RMS 0.08.

\paragraph{Late optimization and acceptance.}
ObsRefine uses Adam~\citep{kingma2015adam} with learning rate 0.03,
four to eight iterations, correction RMS at most 0.30, and regularizer
weights $\lambda_z=0.02$ and $\lambda_x=0.05$. After at least four
iterations, optimization stops on reaching a 50\% observation-error
reduction or after two consecutive relative gains below 0.5\%.
Candidate eligibility requires at least 1\% observation-error reduction,
a structure-score increase of at most
$0.002+0.01|L_{\mathrm{stru}}(\hat x_{0,k};y)|$,
and retention of at least 95\% of the reference detail statistic. These tests are applied to decoded
proposals and re-evaluated endpoints. The smallest passing proposal
strength is tested in the live state first, followed, if necessary,
by the observation-best screened strength when distinct. This is a
bounded search, not an exhaustive minimum over all live actions.

\paragraph{Observers.}
The observation objective uses average-pooling scales $\{1,2,4\}$,
robust-penalty smoothing constant $10^{-3}$, and an input-estimated
uncertainty floor clipped to $[0.01,0.20]$. Haze and illumination
parameters are estimated from the input and fixed during late
optimization. Regional structure uses a $9\times16$ grid, combining
the overall mean with the mean over the highest-error 20\% of regions;
edge-magnitude and direction weights are 0.35 and 0.1.
The detail statistic combines locally contrast-normalized mid-band
responses with box-filter sizes 3, 7, and 15 and weights 0.65 and 0.35.
Its normalization constant is $10^{-4}$, and trimmed RMS excludes
the lowest and highest 10\% of absolute responses. Full mathematical
definitions remain in the controller-details appendix.

\subsection{Inference time, model evaluations, and peak memory}
\label{app:inference-time}
\begingroup

RestoreSteer requires more inference time and backbone evaluations than
Native and FlowSteer, but fewer than PnP-Flow on the reported tasks.
We characterize wall-clock time, model evaluations, and peak allocated
memory separately.

\paragraph{Wall-clock time.}
Table~\ref{tab:inference-time} reports mean recorded inference times over
50 images per task on NVIDIA A800 80GB PCIe GPUs. Model loading and
metric evaluation are excluded. Native, FlowSteer, and RestoreSteer use
40 Qwen or 50 FLUX.2 steps; PnP-Flow retains 100 iterations with five
noise samples per iteration. These are recorded benchmark costs under
the respective schedules, not estimates from step counts.

\begin{table}[htbp]
\centering

\small
\setlength{\tabcolsep}{6pt}
\caption{Mean recorded inference time (s/image) over 50 inputs per task.
Bold marks the lowest cost within each backbone and task.}
\label{tab:inference-time}
\begin{tabular}{@{}llrrrr@{}}
\toprule
Backbone & Method & Dehazing & Low light & SR & Deblurring \\
\midrule
Qwen & Native & \textbf{51.46} & \textbf{91.02} & \textbf{86.91} & \textbf{83.76} \\
Qwen & PnP-Flow & 666.02 & 1179.58 & 1142.73 & 1094.10 \\
Qwen & FlowSteer & 56.62 & 106.21 & 88.99 & 92.56 \\
Qwen & RestoreSteer & 99.04 & 200.04 & 178.73 & 168.69 \\
FLUX.2 & Native & \textbf{73.35} & \textbf{138.03} & \textbf{94.65} & \textbf{134.55} \\
FLUX.2 & PnP-Flow & 265.68 & 1034.84 & 527.21 & 909.34 \\
FLUX.2 & FlowSteer & 75.43 & 167.15 & 100.43 & 141.75 \\
FLUX.2 & RestoreSteer & 104.77 & 272.41 & 278.74 & 261.31 \\
\bottomrule
\end{tabular}
\end{table}

\paragraph{Model evaluations.}
One backbone transformer forward call counts as one model evaluation;
conditional and unconditional guidance branches are counted separately.
Native and FlowSteer therefore require 80 calls for 40 Qwen sampling
steps, or 100 calls for 50 FLUX.2 steps. FlowSteer's corrections add
VAE operations but no backbone calls. PnP-Flow uses 100 iterations
with five denoising samples and two guidance branches, giving
$100\times5\times2=1{,}000$ calls.

Table~\ref{tab:model-evaluations} reports the corresponding counts.
RestoreSteer's counts combine native sampling calls with the additional
correction calls recorded in the execution traces.
This accounting agrees with direct instrumentation on all 150
profiled Qwen images.

\begin{table}[htbp]
\centering

\small
\setlength{\tabcolsep}{6pt}
\caption{Backbone evaluations per image, averaged over 50 inputs per
task. VAE operations are excluded from this count.
Bold marks the lowest count within each backbone and task, including ties.}
\label{tab:model-evaluations}
\begin{tabular}{@{}llrrrr@{}}
\toprule
Backbone & Method & Dehazing & Low light & SR & Deblurring \\
\midrule
Qwen & Native & \textbf{80} & \textbf{80} & \textbf{80} & \textbf{80} \\
Qwen & PnP-Flow & 1000 & 1000 & 1000 & 1000 \\
Qwen & FlowSteer & \textbf{80} & \textbf{80} & \textbf{80} & \textbf{80} \\
Qwen & RestoreSteer & 129.92 & 127.80 & 128.32 & 125.08 \\
FLUX.2 & Native & \textbf{100} & \textbf{100} & \textbf{100} & \textbf{100} \\
FLUX.2 & PnP-Flow & 1000 & 1000 & 1000 & 1000 \\
FLUX.2 & FlowSteer & \textbf{100} & \textbf{100} & \textbf{100} & \textbf{100} \\
FLUX.2 & RestoreSteer & 149.24 & 152.36 & 158.40 & 156.12 \\
\bottomrule
\end{tabular}
\end{table}

\paragraph{Peak GPU memory.}
Table~\ref{tab:peak-memory} reports peak CUDA-allocated memory on
NVIDIA A800 80GB PCIe GPUs for two backbones, six tasks, and four
methods (48 profiles). Each task uses one fixed, preselected real
input shared across methods and backbones, using the
original solver budgets. Each profile runs in a fresh process without
warmup; peak tracking is reset after input loading and before inference.
The measurement includes resident model parameters and inference
allocations, excluding model-loading peaks and quality evaluation.

\begin{table}[htbp]
\centering

\small
\setlength{\tabcolsep}{5pt}
\caption{Peak CUDA-allocated GPU memory (GiB). Bold marks the lowest value within each backbone and task,
including ties.}
\label{tab:peak-memory}
\resizebox{\linewidth}{!}{%
\begin{tabular}{@{}llrrrrrr@{}}
\toprule
Backbone & Method & Denoising & Dehazing & Low light & SR & Deblurring & Colorization \\
\midrule
Qwen & Native & \textbf{55.82} & \textbf{55.79} & \textbf{57.93} & \textbf{57.91} & \textbf{57.45} & \textbf{55.84} \\
Qwen & PnP-Flow & 56.39 & 57.44 & 71.17 & 71.04 & 69.13 & 58.18 \\
Qwen & FlowSteer & \textbf{55.82} & \textbf{55.79} & 57.94 & \textbf{57.91} & \textbf{57.45} & \textbf{55.84} \\
Qwen & RestoreSteer & 56.43 & 57.50 & 71.40 & 71.24 & 69.31 & 58.25 \\
FLUX.2 & Native & \textbf{17.46} & \textbf{17.60} & \textbf{19.48} & \textbf{19.46} & \textbf{19.20} & \textbf{17.70} \\
FLUX.2 & PnP-Flow & 18.83 & 19.55 & 28.76 & 28.67 & 27.39 & 20.03 \\
FLUX.2 & FlowSteer & \textbf{17.46} & \textbf{17.60} & 19.49 & 19.47 & \textbf{19.20} & \textbf{17.70} \\
FLUX.2 & RestoreSteer & 18.87 & 19.61 & 28.99 & 28.88 & 27.58 & 20.10 \\
\bottomrule
\end{tabular}%
}
\end{table}

The additional backbone calls evaluate corrections at selected
intervention steps. The remaining runtime overhead mainly comes from
repeated VAE decoding and backward passes during Adam-based latent
refinement. These iterations differentiate through the decoder rather
than repeatedly evaluating the backbone; backbone-call counts therefore
do not capture the full inference cost. Decoder backward passes also
contribute to the additional memory requirement. This inference overhead
remains a practical limitation of the current training-free method.
\endgroup

\subsection{Random seeds and evaluation protocol}
\label{app:exp-records}

\paragraph{Random seeds.}
All quantitative experiments use seed 12345 for every image and
method, including Native, PnP-Flow, FlowSteer, RestoreSteer, component
ablations, timing and order comparisons, and the additional baseline
validation and noise-window experiments. Inputs, prompts, output canvases,
and evaluation settings are held fixed across the corresponding methods
and variants. Each reported configuration uses one generation per image;
the benchmark's source selection and crop coordinates remain fixed by
the existing manifests.

\paragraph{Evaluation procedure.}
We evaluate saved final outputs against the paired references specified
by the benchmark manifests. Sample identifiers establish the correspondence
between inputs, references, and outputs. All methods use the same
task-specific output canvas and the RGB metric protocol described in
Appendix~\ref{app:exp-data}.

\paragraph{Qualitative presentation.}
The qualitative figure uses final outputs from the quantitative
experiments. We assemble corresponding inputs, restored images, and
references into a single comparison grid, preserving image content
without additional restoration or contrast adjustment.

\section{Additional qualitative comparisons}
\label{app:additional-qualitative}

We present additional examples selected to illustrate improvements in scene
correspondence, appearance, and detail. Qwen-Image-Edit and FLUX.2 are shown
in separate groups; corresponding sets use the same inputs. Rows cover
denoising, dehazing, low light, super-resolution, deblurring, and colorization.
The comparisons use saved final outputs, with full image content and aspect
ratios preserved and no additional restoration or contrast adjustment.

\begin{figure}[ht!]
\centering
\includegraphics[
  width=\linewidth,
  height=0.73\textheight,
  keepaspectratio
]{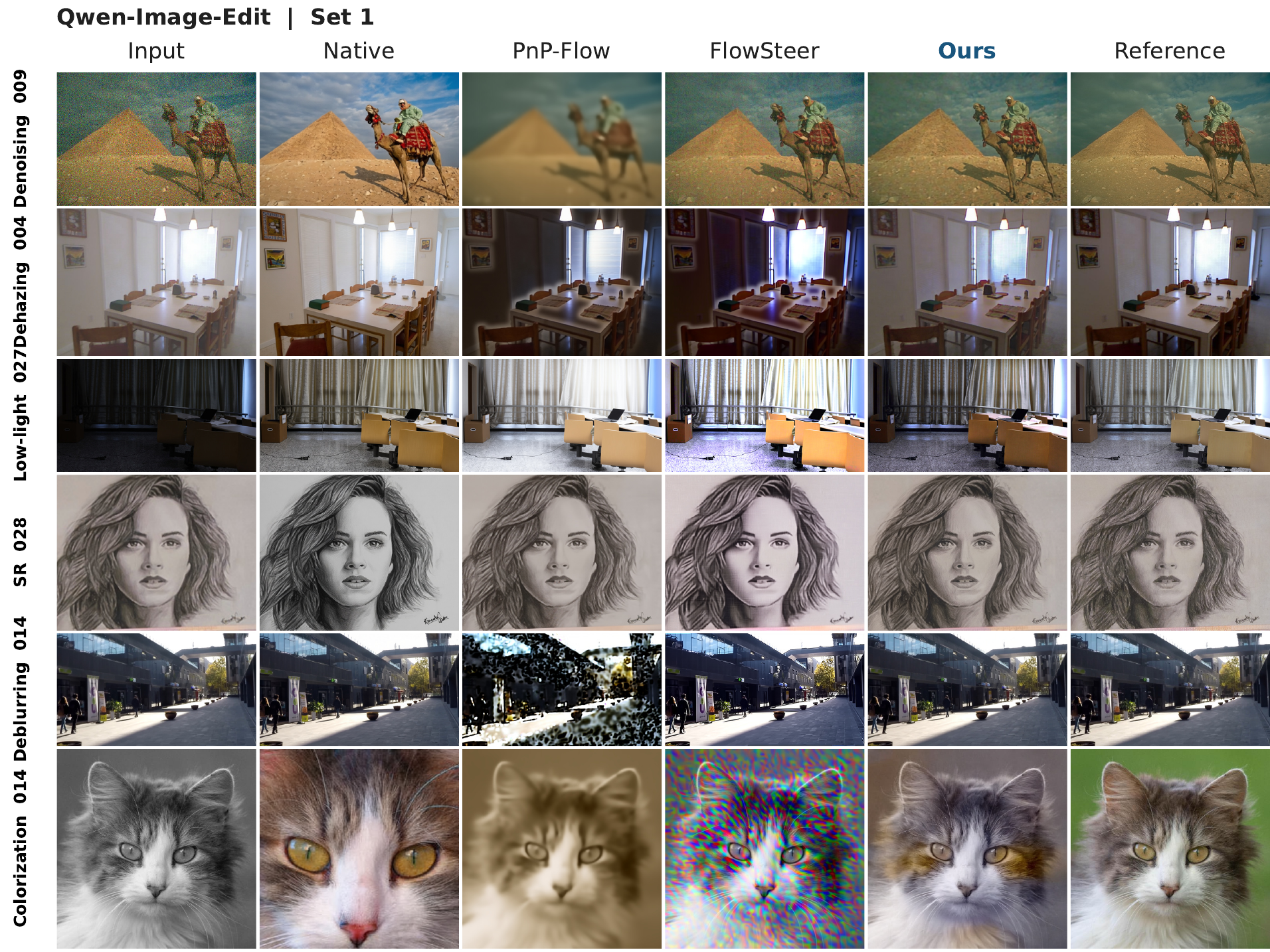}
\caption{\textbf{Additional comparisons on Qwen-Image-Edit (set 1).}
Columns show the input, native editor, PnP-Flow, FlowSteer, RestoreSteer,
and reference. Row labels identify the task and sample.}
\label{fig:app-qwen-set1}
\end{figure}

\begin{figure}[ht!]
\centering
\includegraphics[
  width=\linewidth,
  height=0.73\textheight,
  keepaspectratio
]{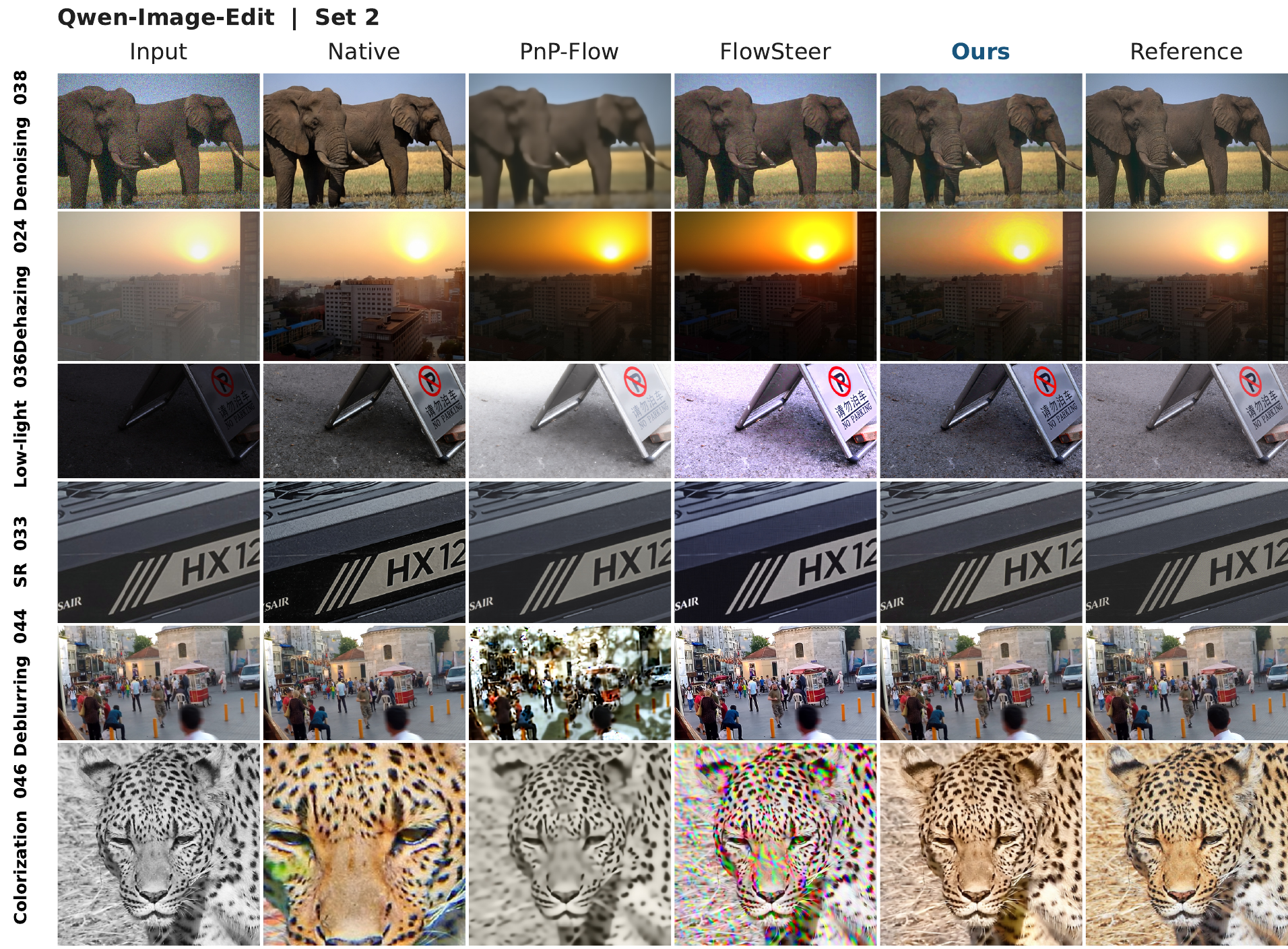}
\caption{\textbf{Additional comparisons on Qwen-Image-Edit (set 2).}
Columns show the input, native editor, PnP-Flow, FlowSteer, RestoreSteer,
and reference. Row labels identify the task and sample.}
\label{fig:app-qwen-set2}
\end{figure}

\begin{figure}[ht!]
\centering
\includegraphics[
  width=\linewidth,
  height=0.73\textheight,
  keepaspectratio
]{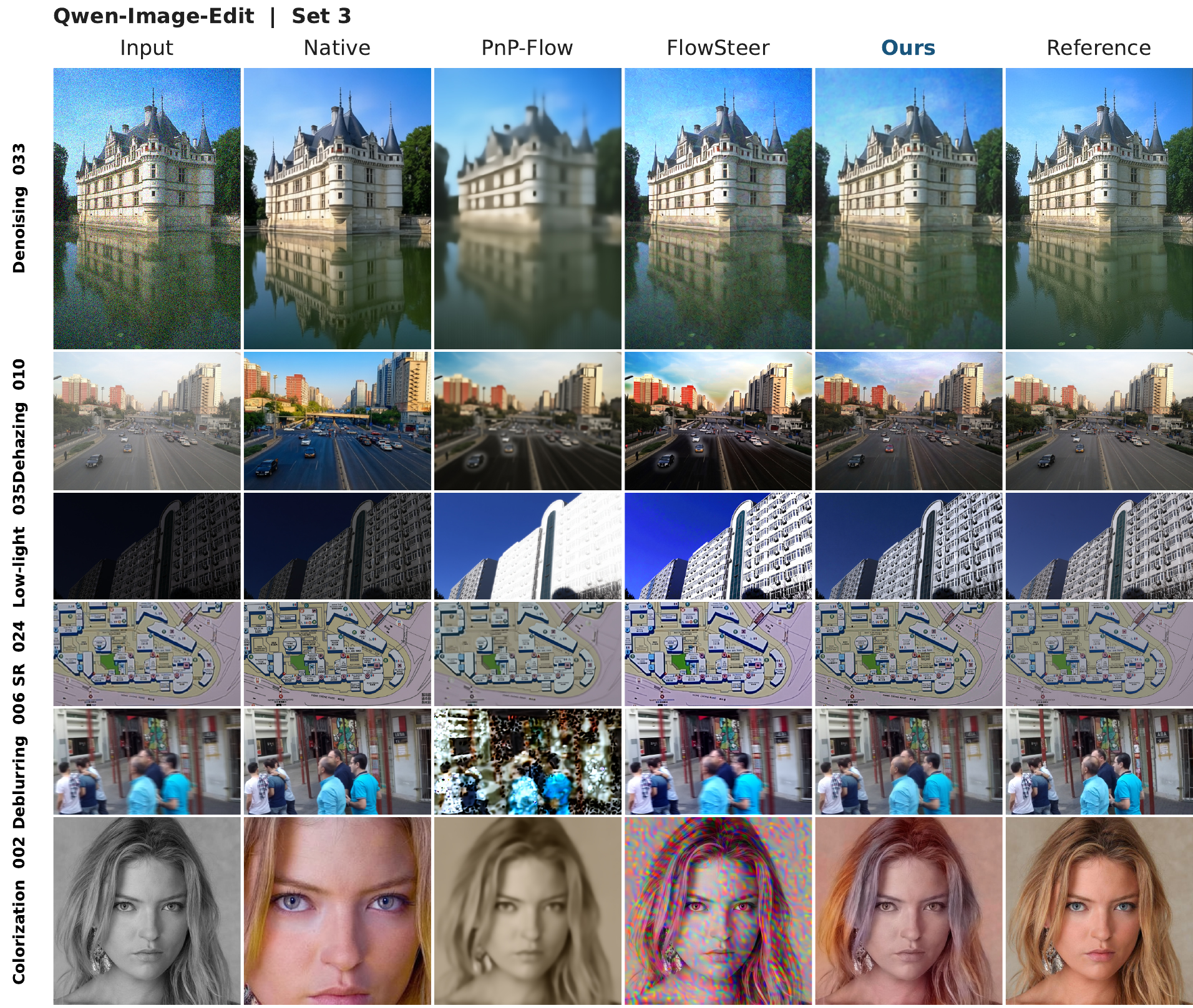}
\caption{\textbf{Additional comparisons on Qwen-Image-Edit (set 3).}
Columns show the input, native editor, PnP-Flow, FlowSteer, RestoreSteer,
and reference. Row labels identify the task and sample.}
\label{fig:app-qwen-set3}
\end{figure}

\begin{figure}[ht!]
\centering
\includegraphics[
  width=\linewidth,
  height=0.73\textheight,
  keepaspectratio
]{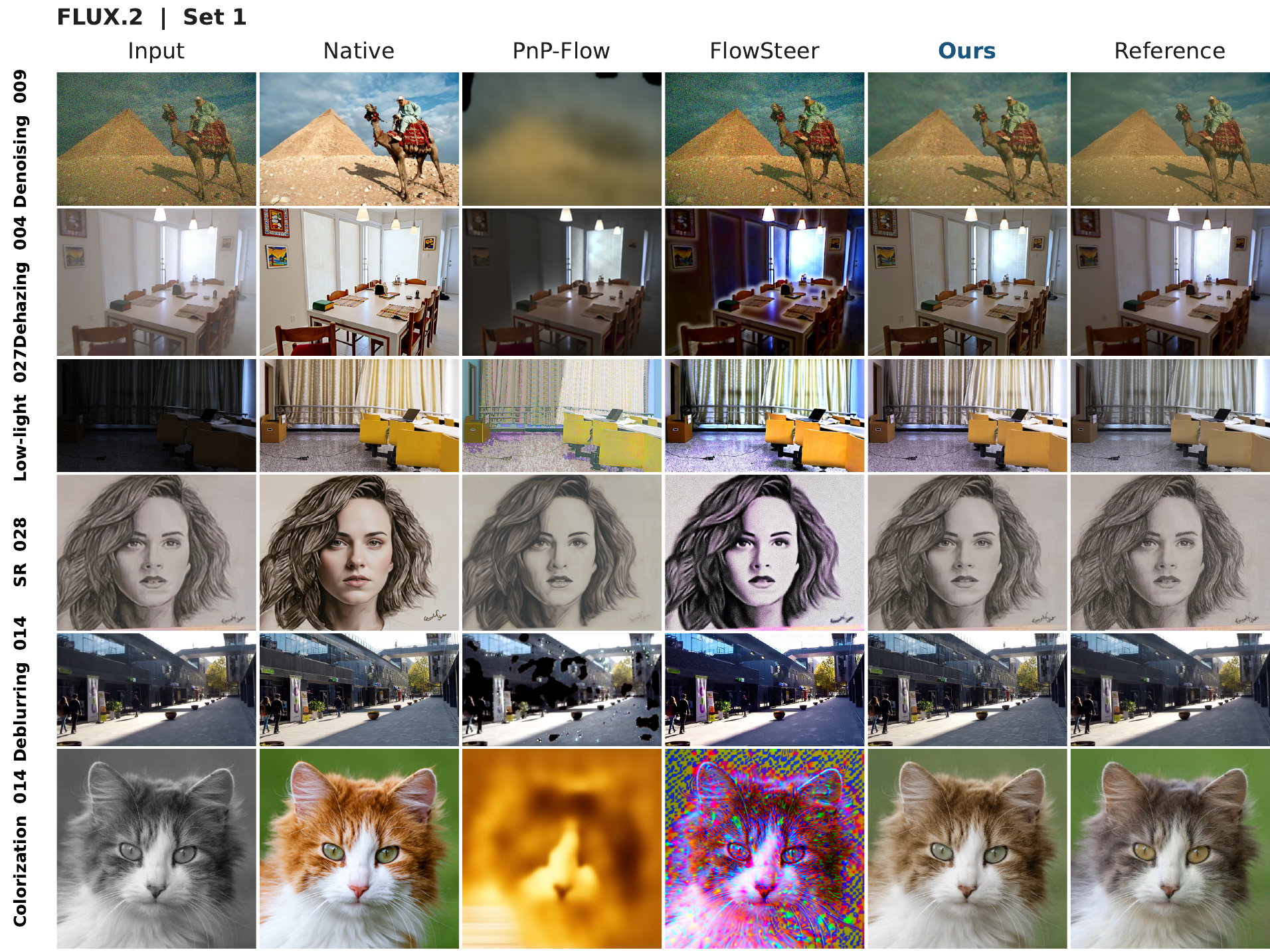}
\caption{\textbf{Additional comparisons on FLUX.2 (set 1).}
Columns show the input, native editor, PnP-Flow, FlowSteer, RestoreSteer,
and reference. Row labels identify the task and sample.}
\label{fig:app-flux2-set1}
\end{figure}

\begin{figure}[ht!]
\centering
\includegraphics[
  width=\linewidth,
  height=0.73\textheight,
  keepaspectratio
]{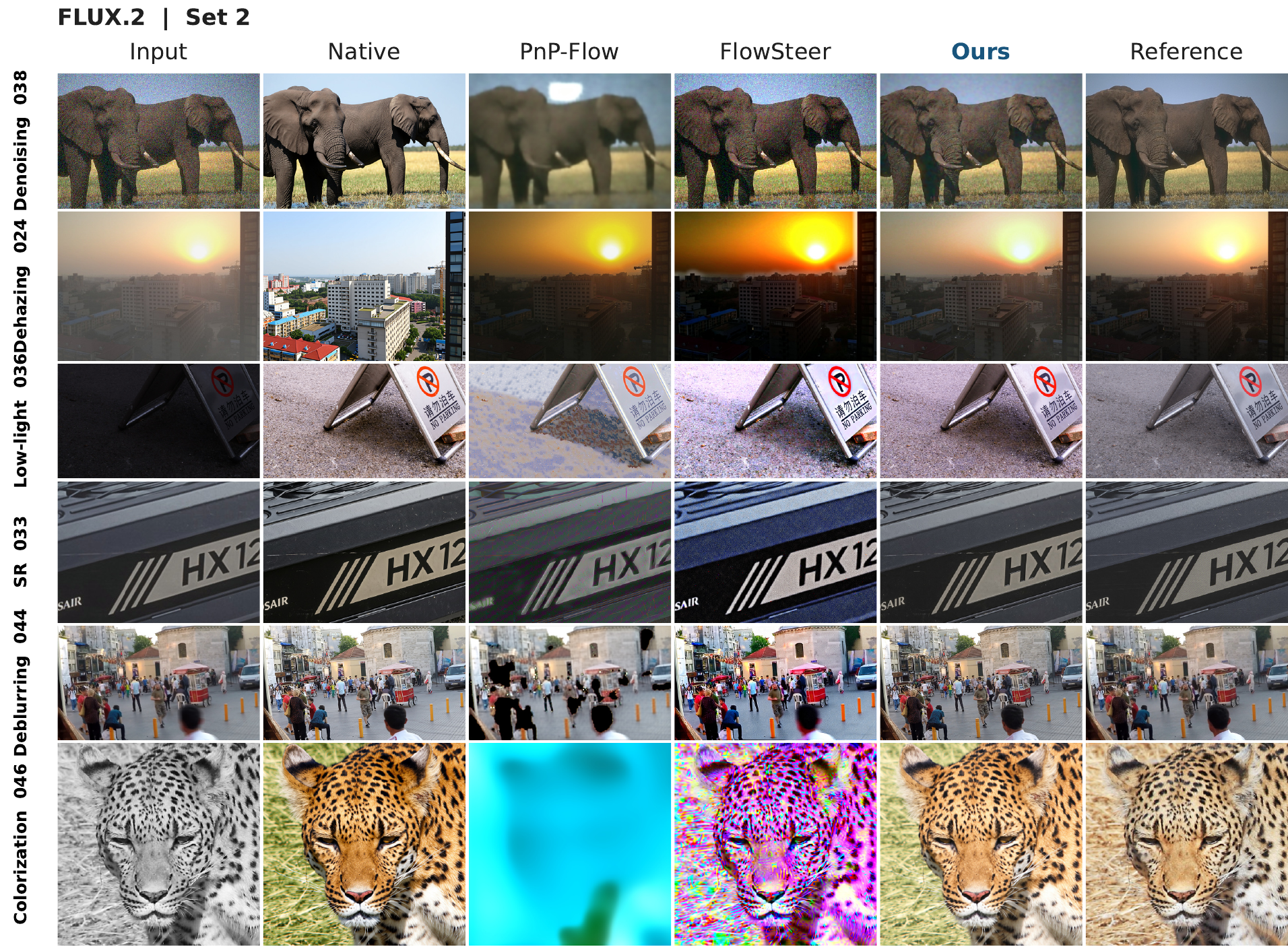}
\caption{\textbf{Additional comparisons on FLUX.2 (set 2).}
Columns show the input, native editor, PnP-Flow, FlowSteer, RestoreSteer,
and reference. Row labels identify the task and sample.}
\label{fig:app-flux2-set2}
\end{figure}

\begin{figure}[ht!]
\centering
\includegraphics[
  width=\linewidth,
  height=0.73\textheight,
  keepaspectratio
]{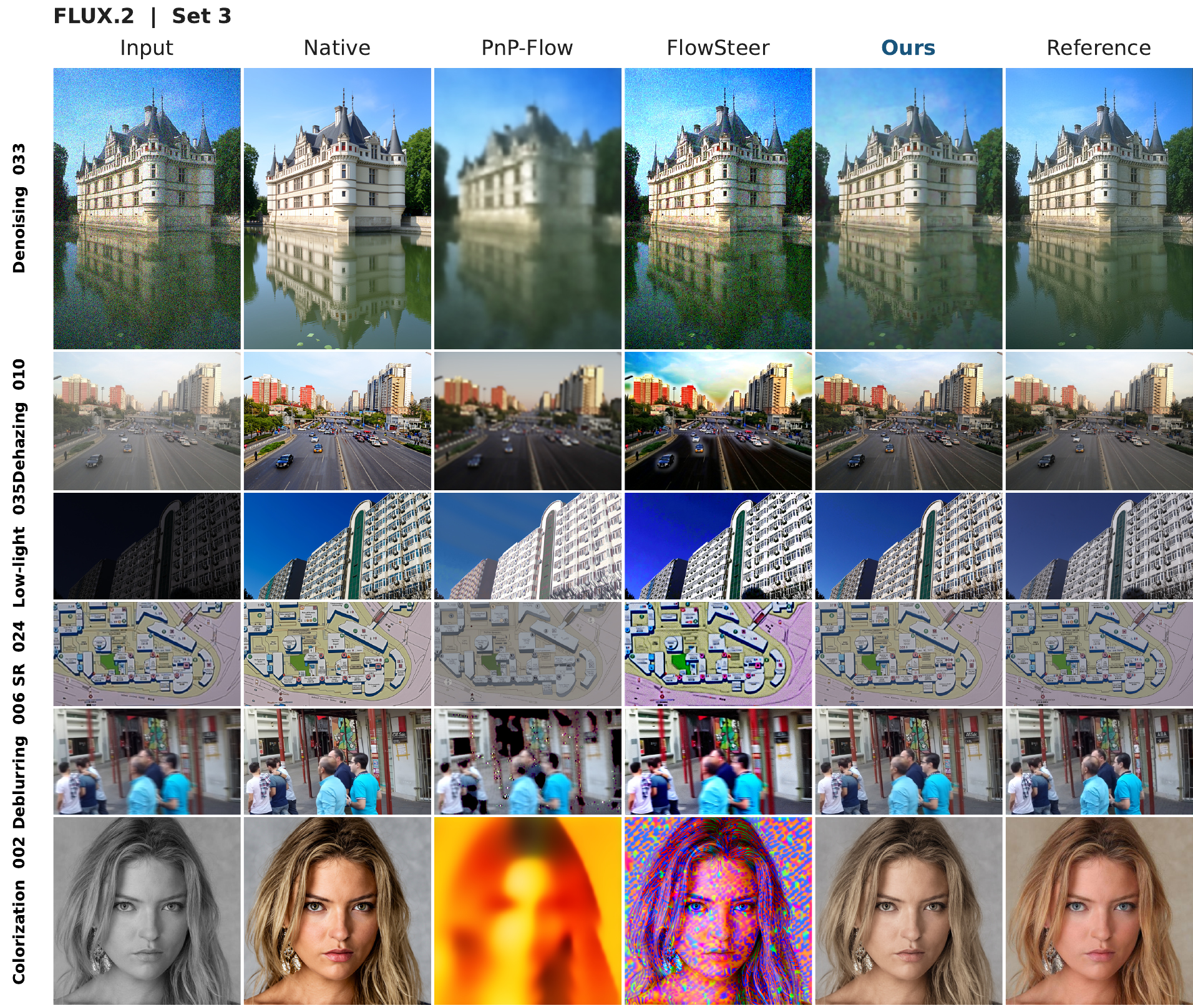}
\caption{\textbf{Additional comparisons on FLUX.2 (set 3).}
Columns show the input, native editor, PnP-Flow, FlowSteer, RestoreSteer,
and reference. Row labels identify the task and sample.}
\label{fig:app-flux2-set3}
\end{figure}

\clearpage
  \section{Visualization of the sampling process}
  \label{app:sampling-process}

\begin{figure}[ht!]
    \centering

    {\small\textbf{(a) Clean endpoint predictions}\par}
    \smallskip
    \includegraphics[width=\linewidth]{
      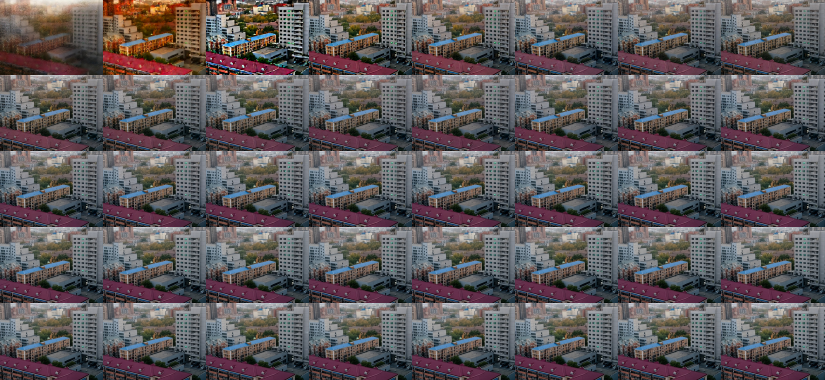
    }

    \medskip
    {\small\textbf{(b) Decoded sampling states}\par}
    \smallskip
    \includegraphics[width=\linewidth]{
      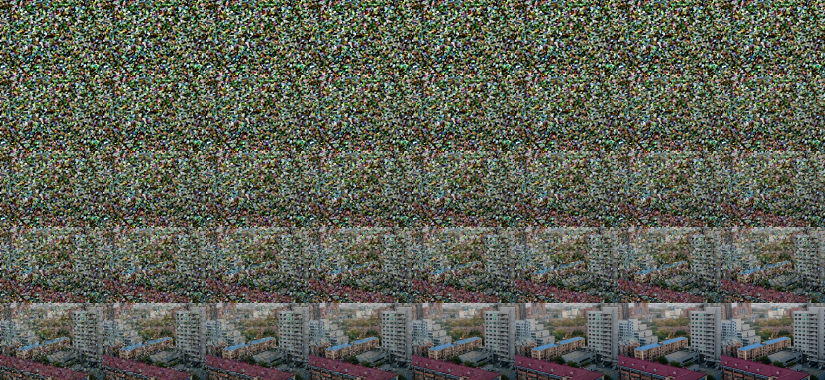
    }

    \caption{\textbf{Sampling process of native Qwen-Image-Edit
    on HAZE-014.}
    (a) Current clean endpoint predictions at the recorded sampling steps.
    (b) Decoded live latent states at the corresponding sampling steps.
    Each grid shows all 40 sampling steps in chronological order,
    from left to right and top to bottom.}
    \label{fig:app-native-sampling}
  \end{figure}

\begin{figure}[ht!]
    \centering

    {\small\textbf{(a) Clean endpoint predictions}\par}
    \smallskip
    \includegraphics[width=\linewidth]{
      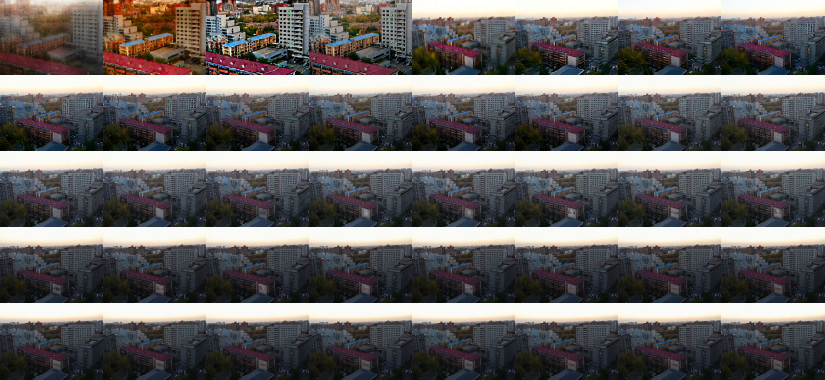
    }

    \medskip
    {\small\textbf{(b) Decoded sampling states}\par}
    \smallskip
    \includegraphics[width=\linewidth]{
      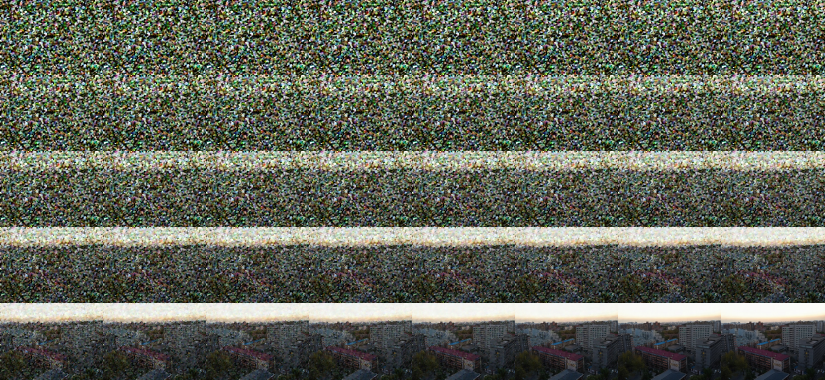
    }

    \caption{\textbf{Sampling process of RestoreSteer
    on Qwen-Image-Edit for HAZE-014.}
    (a) Current clean endpoint predictions along the controlled trajectory.
    (b) Decoded live latent states at the corresponding sampling steps.
    Each grid shows all 40 sampling steps in chronological order,
    from left to right and top to bottom.}
    \label{fig:app-restoresteer-sampling}
  \end{figure}

  Figures~\ref{fig:app-native-sampling}
  and~\ref{fig:app-restoresteer-sampling} visualize the sampling
  process of native Qwen-Image-Edit and RestoreSteer on the same
  dehazing example. For each method, the upper grid
  shows the current clean endpoint predictions, while the lower
  grid shows decoded live latent states. Each grid contains
all 40 sampling steps arranged in five rows and eight columns,
with sampling progressing from left to right and top to bottom.
  These visualizations distinguish the evolving clean-image
  prediction from the noisy state through which sampling proceeds.

  \clearpage

  \clearpage

\end{document}

%% file: math_commands.tex
\usepackage{amsmath,amsfonts,bm}

\def\eqref#1{equation~\ref{#1}}

\def\1{\bm{1}}

\DeclareMathAlphabet{\mathsfit}{\encodingdefault}{\sfdefault}{m}{sl}
\SetMathAlphabet{\mathsfit}{bold}{\encodingdefault}{\sfdefault}{bx}{n}



%% file: iclr2027_conference.bib
@inproceedings{lipman2023flow,
  title={Flow Matching for Generative Modeling},
  author={Lipman, Yaron and Chen, Ricky T. Q. and Ben-Hamu, Heli and Nickel, Maximilian and Le, Matt},
  booktitle={International Conference on Learning Representations},
  year={2023},
  verification_url={https://arxiv.org/abs/2210.02747}
}

@inproceedings{liu2023rectified,
  title={Flow Straight and Fast: Learning to Generate and Transfer Data with Rectified Flow},
  author={Liu, Xingchao and Gong, Chengyue and Liu, Qiang},
  booktitle={International Conference on Learning Representations},
  year={2023},
  verification_url={https://arxiv.org/abs/2209.03003}
}

@article{qwenimage2025,
  title={{Qwen-Image} Technical Report},
  author={Wu, Chenfei and Li, Jiahao and Zhou, Jingren and Lin, Junyang and
          Gao, Kaiyuan and Yan, Kun and Yin, Sheng-ming and Bai, Shuai and
          Xu, Xiao and Chen, Yilei and Chen, Yuxiang and Tang, Zecheng and
          Zhang, Zekai and Wang, Zhengyi and Yang, An and Yu, Bowen and
          Cheng, Chen and Liu, Dayiheng and Li, Deqing and Zhang, Hang and
          Meng, Hao and Wei, Hu and Ni, Jingyuan and Chen, Kai and Cao, Kuan
          and Peng, Liang and Qu, Lin and Wu, Minggang and Wang, Peng and
          Yu, Shuting and Wen, Tingkun and Feng, Wensen and Xu, Xiaoxiao and
          Wang, Yi and Zhang, Yichang and Zhu, Yongqiang and Wu, Yujia and
          Cai, Yuxuan and Liu, Zenan},
  journal={arXiv preprint arXiv:2508.02324},
  year={2025}
}

@inproceedings{chung2023dps,
  title={Diffusion Posterior Sampling for General Noisy Inverse Problems},
  author={Chung, Hyungjin and Kim, Jeongsol and McCann, Michael T. and Klasky, Marc L. and Ye, Jong Chul},
  booktitle={International Conference on Learning Representations},
  year={2023},
  verification_url={https://openreview.net/forum?id=OnD9zGAGT0k}
}

@inproceedings{wang2023ddnm,
  title={Zero-Shot Image Restoration Using Denoising Diffusion Null-Space Model},
  author={Wang, Yinhuai and Yu, Jiwen and Zhang, Jian},
  booktitle={International Conference on Learning Representations},
  year={2023},
  verification_url={https://openreview.net/forum?id=mRieQgMtNTQ}
}

@inproceedings{pnpflow2024,
  title={{PnP-Flow}: Plug-and-Play Image Restoration with Flow Matching},
  author={Martin, S{\'e}gol{\`e}ne and Gagneux, Anne and Hagemann, Paul and Steidl, Gabriele},
  booktitle={International Conference on Learning Representations},
  year={2025},
  verification_url={https://openreview.net/forum?id=5AtHrq3B5R}
}

@inproceedings{wickremasinghe2025flowsteer,
  title={{FlowSteer}: Conditioning Flow Field for Consistent Image Restoration},
  author={Wickremasinghe, Tharindu and Qi, Chenyang and Weligampola, Harshana and Tu, Zhengzhong and Chan, Stanley H.},
  booktitle={Proceedings of the IEEE/CVF Conference on Computer Vision and Pattern Recognition Findings},
  pages={5106--5116},
  year={2026},
  verification_url={https://openaccess.thecvf.com/content/CVPR2026F/html/Wickremasinghe_FlowSteer_Conditioning_Flow_Field_for_Consistent_Image_Restoration_CVPRF_2026_paper.html}
}

@misc{flux22025,
  title={{FLUX.2}: Frontier Visual Intelligence},
  author={{Black Forest Labs}},
  year={2025},
  howpublished={Black Forest Labs technical release},
  verification_url={https://bfl.ai/blog/flux-2}
}

@inproceedings{kingma2015adam,
  title={Adam: A Method for Stochastic Optimization},
  author={Kingma, Diederik P. and Ba, Jimmy},
  booktitle={International Conference on Learning Representations},
  year={2015},
  verification_url={https://arxiv.org/abs/1412.6980}
}

@inproceedings{lin2024diffbir,
  title={{DiffBIR}: Toward Blind Image Restoration with Generative Diffusion Prior},
  author={Lin, Xinqi and He, Jingwen and Chen, Ziyan and Lyu, Zhaoyang and Dai, Bo and Yu, Fanghua and Qiao, Yu and Ouyang, Wanli and Dong, Chao},
  booktitle={European Conference on Computer Vision},
  pages={430--448},
  year={2024},
  verification_url={https://www.ecva.net/papers/eccv_2024/papers_ECCV/html/7690_ECCV_2024_paper.php}
}

@inproceedings{yu2024supir,
  title={Scaling Up to Excellence: Practicing Model Scaling for Photo-Realistic Image Restoration in the Wild},
  author={Yu, Fanghua and Gu, Jinjin and Li, Zheyuan and Hu, Jinfan and Kong, Xiangtao and Wang, Xintao and He, Jingwen and Qiao, Yu and Dong, Chao},
  booktitle={IEEE/CVF Conference on Computer Vision and Pattern Recognition},
  pages={25669--25680},
  year={2024},
  verification_url={https://openaccess.thecvf.com/content/CVPR2024/html/Yu_Scaling_Up_to_Excellence_Practicing_Model_Scaling_for_Photo-Realistic_Image_CVPR_2024_paper.html}
}

@article{ashburner2007fast,
  title={A Fast Diffeomorphic Image Registration Algorithm},
  author={Ashburner, John},
  journal={NeuroImage},
  volume={38},
  number={1},
  pages={95--113},
  year={2007},
  verification_url={https://doi.org/10.1016/j.neuroimage.2007.07.007}
}

@article{dalca2019unsupervised,
  title={Unsupervised Learning of Probabilistic Diffeomorphic Registration for Images and Surfaces},
  author={Dalca, Adrian V. and Balakrishnan, Guha and Guttag, John and Sabuncu, Mert R.},
  journal={Medical Image Analysis},
  volume={57},
  pages={226--236},
  year={2019},
  verification_url={https://doi.org/10.1016/j.media.2019.07.006}
}

@article{li2019reside,
  title={Benchmarking Single-Image Dehazing and Beyond},
  author={Li, Boyi and Ren, Wenqi and Fu, Dengpan and Tao, Dacheng and Feng, Dan and Zeng, Wenjun and Wang, Zhangyang},
  journal={IEEE Transactions on Image Processing},
  volume={28},
  number={1},
  pages={492--505},
  year={2019},
  verification_url={https://doi.org/10.1109/TIP.2018.2867951}
}

@inproceedings{cai2019realsr,
  title={Toward Real-World Single Image Super-Resolution: A New Benchmark and a New Model},
  author={Cai, Jianrui and Zeng, Hui and Yong, Hongwei and Cao, Zisheng and Zhang, Lei},
  booktitle={IEEE/CVF International Conference on Computer Vision},
  pages={3086--3095},
  year={2019},
  verification_url={https://openaccess.thecvf.com/content_ICCV_2019/html/Cai_Toward_Real-World_Single_Image_Super-Resolution_A_New_Benchmark_and_a_ICCV_2019_paper.html}
}

@inproceedings{nah2017deep,
  title={Deep Multi-Scale Convolutional Neural Network for Dynamic Scene Deblurring},
  author={Nah, Seungjun and Kim, Tae Hyun and Lee, Kyoung Mu},
  booktitle={IEEE Conference on Computer Vision and Pattern Recognition},
  pages={257--265},
  year={2017},
  verification_url={https://openaccess.thecvf.com/content_cvpr_2017/html/Nah_Deep_Multi-Scale_Convolutional_CVPR_2017_paper.html}
}

@article{wang2004ssim,
  title={Image Quality Assessment: From Error Visibility to Structural Similarity},
  author={Wang, Zhou and Bovik, Alan C. and Sheikh, Hamid R. and Simoncelli, Eero P.},
  journal={IEEE Transactions on Image Processing},
  volume={13},
  number={4},
  pages={600--612},
  year={2004},
  verification_url={https://doi.org/10.1109/TIP.2003.819861}
}

@inproceedings{zhang2018lpips,
  title={The Unreasonable Effectiveness of Deep Features as a Perceptual Metric},
  author={Zhang, Richard and Isola, Phillip and Efros, Alexei A. and Shechtman, Eli and Wang, Oliver},
  booktitle={IEEE Conference on Computer Vision and Pattern Recognition},
  pages={586--595},
  year={2018},
  verification_url={https://openaccess.thecvf.com/content_cvpr_2018/html/Zhang_The_Unreasonable_Effectiveness_CVPR_2018_paper.html}
}

@inproceedings{wang2025reed,
  title={From Abyssal Darkness to Blinding Glare: A Benchmark on Extreme Exposure Correction in Real World},
  author={Wang, Bo and Fu, Huiyuan and Huang, Zhiye and Zhang, Siru and Wang, Xin and Ma, Huadong},
  booktitle={Proceedings of the IEEE/CVF International Conference on Computer Vision},
  pages={7666--7675},
  year={2025},
  verification_url={https://openaccess.thecvf.com/content/ICCV2025/html/Wang_From_Abyssal_Darkness_to_Blinding_Glare_A_Benchmark_on_Extreme_Exposure_ICCV_2025_paper.html}
}

@inproceedings{martin2001database,
  title={A Database of Human Segmented Natural Images and its Application to Evaluating Segmentation Algorithms and Measuring Ecological Statistics},
  author={Martin, David and Fowlkes, Charless and Tal, Doron and Malik, Jitendra},
  booktitle={Proceedings of the IEEE International Conference on Computer Vision},
  volume={2},
  pages={416--423},
  year={2001},
  verification_url={https://www2.eecs.berkeley.edu/Research/Projects/CS/vision/bsds/}
}

@inproceedings{benhamu2024dflow,
  title={{D-Flow}: Differentiating through Flows for Controlled Generation},
  author={Ben-Hamu, Heli and Puny, Omri and Gat, Itai and Karrer, Brian and Singer, Uriel and Lipman, Yaron},
  booktitle={Proceedings of the 41st International Conference on Machine Learning},
  series={Proceedings of Machine Learning Research},
  volume={235},
  pages={3462--3483},
  year={2024},
  verification_url={https://proceedings.mlr.press/v235/ben-hamu24a.html}
}

@inproceedings{meng2022sdedit,
  title={{SDEdit}: Guided Image Synthesis and Editing with Stochastic Differential Equations},
  author={Meng, Chenlin and He, Yutong and Song, Yang and Song, Jiaming and Wu, Jiajun and Zhu, Jun-Yan and Ermon, Stefano},
  booktitle={International Conference on Learning Representations},
  year={2022},
  verification_url={https://openreview.net/forum?id=aBsCjcPu_tE}
}

@inproceedings{brooks2023instructpix2pix,
  title={{InstructPix2Pix}: Learning to Follow Image Editing Instructions},
  author={Brooks, Tim and Holynski, Aleksander and Efros, Alexei A.},
  booktitle={IEEE/CVF Conference on Computer Vision and Pattern Recognition},
  pages={18392--18402},
  year={2023},
  verification_url={https://openaccess.thecvf.com/content/CVPR2023/html/Brooks_InstructPix2Pix_Learning_To_Follow_Image_Editing_Instructions_CVPR_2023_paper.html}
}

@inproceedings{esser2024rectified,
  title={Scaling Rectified Flow Transformers for High-Resolution Image Synthesis},
  author={Esser, Patrick and Kulal, Sumith and Blattmann, Andreas and Entezari, Rahim and M{\"u}ller, Jonas and Saini, Harry and Levi, Yam and Lorenz, Dominik and Sauer, Axel and Boesel, Frederic and Podell, Dustin and Dockhorn, Tim and English, Zion and Rombach, Robin},
  booktitle={Proceedings of the 41st International Conference on Machine Learning},
  series={Proceedings of Machine Learning Research},
  volume={235},
  pages={12606--12633},
  year={2024},
  verification_url={https://proceedings.mlr.press/v235/esser24a.html}
}

@inproceedings{kingma2014vae,
  title={Auto-Encoding Variational Bayes},
  author={Kingma, Diederik P. and Welling, Max},
  booktitle={International Conference on Learning Representations},
  year={2014},
  verification_url={https://arxiv.org/abs/1312.6114}
}

@inproceedings{rombach2022latent,
  title={High-Resolution Image Synthesis with Latent Diffusion Models},
  author={Rombach, Robin and Blattmann, Andreas and Lorenz, Dominik and Esser, Patrick and Ommer, Bj{\"o}rn},
  booktitle={IEEE/CVF Conference on Computer Vision and Pattern Recognition},
  pages={10684--10695},
  year={2022},
  verification_url={https://openaccess.thecvf.com/content/CVPR2022/html/Rombach_High-Resolution_Image_Synthesis_With_Latent_Diffusion_Models_CVPR_2022_paper.html}
}

@inproceedings{chung2022mcg,
  title={Improving Diffusion Models for Inverse Problems using Manifold Constraints},
  author={Chung, Hyungjin and Sim, Byeongsu and Ryu, Dohoon and Ye, Jong Chul},
  booktitle={Advances in Neural Information Processing Systems},
  volume={35},
  year={2022},
  verification_url={https://proceedings.neurips.cc/paper_files/paper/2022/hash/a48e5877c7bf86a513950ab23b360498-Abstract-Conference.html}
}

@inproceedings{kawar2022ddrm,
  title={Denoising Diffusion Restoration Models},
  author={Kawar, Bahjat and Elad, Michael and Ermon, Stefano and Song, Jiaming},
  booktitle={Advances in Neural Information Processing Systems},
  volume={35},
  year={2022},
  verification_url={https://proceedings.neurips.cc/paper_files/paper/2022/hash/95504595b6169131b6ed6cd72eb05616-Abstract-Conference.html}
}

@inproceedings{song2023pigd,
  title={Pseudoinverse-Guided Diffusion Models for Inverse Problems},
  author={Song, Jiaming and Vahdat, Arash and Mardani, Morteza and Kautz, Jan},
  booktitle={International Conference on Learning Representations},
  year={2023},
  verification_url={https://research.nvidia.com/labs/lpr/publication/song2023pseudoinverse/}
}

@article{wang2023stablesr,
  title={Exploiting Diffusion Prior for Real-World Image Super-Resolution},
  author={Wang, Jianyi and Yue, Zongsheng and Zhou, Shangchen and Chan, Kelvin C. K. and Loy, Chen Change},
  journal={International Journal of Computer Vision},
  volume={132},
  number={12},
  pages={5929--5949},
  year={2024},
  verification_url={https://doi.org/10.1007/s11263-024-02168-7}
}

@inproceedings{wu2024seesr,
  title={{SeeSR}: Towards Semantics-Aware Real-World Image Super-Resolution},
  author={Wu, Rongyuan and Yang, Tao and Sun, Lingchen and Zhang, Zhengqiang and Li, Shuai and Zhang, Lei},
  booktitle={IEEE/CVF Conference on Computer Vision and Pattern Recognition},
  pages={25456--25467},
  year={2024},
  verification_url={https://openaccess.thecvf.com/content/CVPR2024/html/Wu_SeeSR_Towards_Semantics-Aware_Real-World_Image_Super-Resolution_CVPR_2024_paper.html}
}

@inproceedings{yang2024pasd,
  title={Pixel-Aware Stable Diffusion for Realistic Image Super-Resolution and Personalized Stylization},
  author={Yang, Tao and Wu, Rongyuan and Ren, Peiran and Xie, Xuansong and Zhang, Lei},
  booktitle={European Conference on Computer Vision},
  pages={74--91},
  year={2024},
  verification_url={https://www.ecva.net/papers/eccv_2024/papers_ECCV/html/1705_ECCV_2024_paper.php}
}

@inproceedings{conde2024instructir,
  title={{InstructIR}: High-Quality Image Restoration Following Human Instructions},
  author={Conde, Marcos V. and Geigle, Gregor and Timofte, Radu},
  booktitle={European Conference on Computer Vision},
  pages={1--21},
  year={2024},
  verification_url={https://www.ecva.net/papers/eccv_2024/papers_ECCV/html/5238_ECCV_2024_paper.php}
}

@inproceedings{potlapalli2023promptir,
  title={{PromptIR}: Prompting for All-in-One Blind Image Restoration},
  author={Potlapalli, Vaishnav and Zamir, Syed Waqas and Khan, Salman and Khan, Fahad Shahbaz},
  booktitle={Advances in Neural Information Processing Systems},
  volume={36},
  year={2023},
  verification_url={https://proceedings.neurips.cc/paper_files/paper/2023/hash/e187897ed7780a579a0d76fd4a35d107-Abstract-Conference.html}
}

@inproceedings{luo2024daclip,
  title={Controlling Vision-Language Models for Multi-Task Image Restoration},
  author={Luo, Ziwei and Gustafsson, Fredrik K. and Zhao, Zheng and Sj{\"o}lund, Jens and Sch{\"o}n, Thomas B.},
  booktitle={International Conference on Learning Representations},
  year={2024},
  verification_url={https://openreview.net/forum?id=t3vnnLeajU}
}

@inproceedings{jaderberg2015spatial,
  title={Spatial Transformer Networks},
  author={Jaderberg, Max and Simonyan, Karen and Zisserman, Andrew and Kavukcuoglu, Koray},
  booktitle={Advances in Neural Information Processing Systems},
  volume={28},
  year={2015},
  verification_url={https://proceedings.neurips.cc/paper/2015/hash/33ceb07bf4eeb3da587e268d663aba1a-Abstract.html}
}

@inproceedings{charbonnier1994two,
  title={Two Deterministic Half-Quadratic Regularization Algorithms for Computed Imaging},
  author={Charbonnier, Pierre and Blanc-F{\'e}raud, Laure and Aubert, Gilles and Barlaud, Michel},
  booktitle={Proceedings of the IEEE International Conference on Image Processing},
  volume={2},
  pages={168--172},
  year={1994},
  verification_url={https://doi.org/10.1109/ICIP.1994.413553}
}

@inproceedings{barron2019general,
  title={A General and Adaptive Robust Loss Function},
  author={Barron, Jonathan T.},
  booktitle={IEEE/CVF Conference on Computer Vision and Pattern Recognition},
  pages={4331--4339},
  year={2019},
  verification_url={https://openaccess.thecvf.com/content_CVPR_2019/html/Barron_A_General_and_Adaptive_Robust_Loss_Function_CVPR_2019_paper.html}
}

@article{donoho1994ideal,
  title={Ideal Spatial Adaptation by Wavelet Shrinkage},
  author={Donoho, David L. and Johnstone, Iain M.},
  journal={Biometrika},
  volume={81},
  number={3},
  pages={425--455},
  year={1994},
  verification_url={https://doi.org/10.1093/biomet/81.3.425}
}

@article{irani1991improving,
  title={Improving Resolution by Image Registration},
  author={Irani, Michal and Peleg, Shmuel},
  journal={CVGIP: Graphical Models and Image Processing},
  volume={53},
  number={3},
  pages={231--239},
  year={1991},
  verification_url={https://doi.org/10.1016/1049-9652(91)90045-L}
}

@article{he2011single,
  title={Single Image Haze Removal Using Dark Channel Prior},
  author={He, Kaiming and Sun, Jian and Tang, Xiaoou},
  journal={IEEE Transactions on Pattern Analysis and Machine Intelligence},
  volume={33},
  number={12},
  pages={2341--2353},
  year={2011},
  verification_url={https://doi.org/10.1109/TPAMI.2010.168}
}

@article{he2013guided,
  title={Guided Image Filtering},
  author={He, Kaiming and Sun, Jian and Tang, Xiaoou},
  journal={IEEE Transactions on Pattern Analysis and Machine Intelligence},
  volume={35},
  number={6},
  pages={1397--1409},
  year={2013},
  verification_url={https://doi.org/10.1109/TPAMI.2012.213}
}

@article{land1971lightness,
  title={Lightness and Retinex Theory},
  author={Land, Edwin H. and McCann, John J.},
  journal={Journal of the Optical Society of America},
  volume={61},
  number={1},
  pages={1--11},
  year={1971},
  verification_url={https://doi.org/10.1364/JOSA.61.000001}
}

@inproceedings{wei2018deepretinex,
  title={Deep Retinex Decomposition for Low-Light Enhancement},
  author={Wei, Chen and Wang, Wenjing and Yang, Wenhan and Liu, Jiaying},
  booktitle={British Machine Vision Conference},
  year={2018},
  verification_url={https://arxiv.org/abs/1808.04560}
}

@article{levin2004colorization,
  title={Colorization Using Optimization},
  author={Levin, Anat and Lischinski, Dani and Weiss, Yair},
  journal={ACM Transactions on Graphics},
  volume={23},
  number={3},
  pages={689--694},
  year={2004},
  verification_url={https://doi.org/10.1145/1015706.1015780}
}

@inproceedings{qin2025resflow,
  title={Reversing Flow for Image Restoration},
  author={Qin, Haina and Luo, Wenyang and Wang, Libin and Zheng, Dandan and Chen, Jingdong and Yang, Ming and Li, Bing and Hu, Weiming},
  booktitle={Proceedings of the IEEE/CVF Conference on Computer Vision and Pattern Recognition},
  pages={7545--7558},
  year={2025}
}

@inproceedings{rout2025semantic,
  title={Semantic Image Inversion and Editing Using Rectified Stochastic Differential Equations},
  author={Rout, Litu and Chen, Yujia and Ruiz, Nataniel and Caramanis, Constantine and Shakkottai, Sanjay and Chu, Wen-Sheng},
  booktitle={The Thirteenth International Conference on Learning Representations},
  year={2025}
}

@inproceedings{kulikov2025flowedit,
  title={{FlowEdit}: Inversion-Free Text-Based Editing Using Pre-Trained Flow Models},
  author={Kulikov, Vladimir and Kleiner, Matan and Huberman-Spiegelglas, Inbar and Michaeli, Tomer},
  booktitle={Proceedings of the IEEE/CVF International Conference on Computer Vision},
  pages={19721--19730},
  year={2025}
}
